\documentclass{article}

\usepackage{microtype}
\usepackage{graphicx}
\usepackage{subcaption}
\usepackage{booktabs,adjustbox,placeins} 

\usepackage{hyperref}

\usepackage[preprint]{icml2026}

\usepackage{amsmath}
\usepackage{amssymb}
\usepackage{mathtools}
\usepackage{amsthm}
\usepackage{multirow}

\usepackage[capitalize,noabbrev]{cleveref}

\theoremstyle{plain}
\newtheorem{theorem}{Theorem}[section]
\newtheorem{proposition}[theorem]{Proposition}

\theoremstyle{definition}

\theoremstyle{remark}

\usepackage[textsize=tiny]{todonotes}

\icmltitlerunning{Contradictions Live in Cohomology}

\begin{document}

\twocolumn[
  \icmltitle{Contradictions Live in Cohomology}



  \icmlsetsymbol{equal}{*}

  \begin{icmlauthorlist}
    \icmlauthor{Marcus Armstrong}{uh}
  \end{icmlauthorlist}

  \icmlaffiliation{uh}{Department of Computer Science, University of Houston, Houston, TX, USA}

  \icmlcorrespondingauthor{Marcus Armstrong}{miarmstr@cougarnet.uh.edu}

  \icmlkeywords{mechanistic interpretability, multi-turn consistency, linear representations, activation ablation, attention heads, attention sinks, language model reliability}

  \vskip 0.3in
]



\printAffiliationsAndNotice{}  
\begin{abstract}
Autoregressive Transformers and message-passing graph networks perform multi-step reasoning by unrolling a fixed number of layers and projecting terminal states onto a probability simplex via softmax. This paradigm suffers from path-length decay on out-of-distribution (OOD) reasoning horizons and forces high-confidence predictions even when input premises contain cyclic contradictions. We introduce the \textbf{Harmonic Sheaf Reasoner (HSR)}, an architecture that reformulates relational inference as boundary-value harmonic equilibrium on an induced 2-cell cellular sheaf. HSR maps relational clauses into skew-symmetric Lie algebra generators in $\mathfrak{so}(d)$, lifts them surjectively onto $SO(d)$ via the matrix exponential $R_e = \exp(A_e)$, and solves the discrete Dirichlet problem $L_0 X^* = 0$ with Newton-Schulz polar retraction onto $O(d)$. By attaching triangular 2-cells and combining $H^1$ harmonic holonomy projection ($\ker(\Delta_1)$) with 2-cell cocycle curvature, HSR isolates both unfilled cycle conflicts and filled triangle contradictions to trigger selective abstention. We prove that harmonic equilibrium guarantees exact path-invariant composition independent of reasoning length when holonomy on $\pi_1(K^{(2)})$ vanishes, and establish unconditional global lower bounds on the 2-complex obstruction functional for contradictory cycles. Empirically, a $184\text{K}$-parameter HSR model trained on short cycles ($k \le 6$) achieves $1.0000$ accuracy up to $k=20$, $0.9826$ contradiction AUROC across variable-topology complexes, and $1.0000$ belief-revision accuracy on non-abelian $\text{CRRC-}S_4$ composition, outperforming $4.78\text{M}$-parameter position-shifted CoT Transformers, $24$-iteration Looped Transformers, and $6$-layer Graph R-GCNs that converge in-distribution ($1.0000$ at $k=5$) but collapse OOD. Across all $12$ standard GraIL inductive knowledge graph benchmarks, HSR achieves the highest macro-average $\text{MRR}$ ($0.4546$ vs.\ $0.4159$ for Connection-GNN and $0.4110$ for R-GCN) while providing zero-shot cycle verification up to $0.6321$ AUROC.
\end{abstract}

\section{Introduction}
\label{sec:intro}

Autoregressive Transformers and message-passing graph networks execute multi-step relational reasoning by unrolling a fixed stack of layers and projecting terminal states onto a probability simplex via softmax. While effective on in-distribution pattern matching, this paradigm exhibits two structural failure modes on relational reasoning tasks. First, fixed-depth propagation induces path-length decay: models trained on short compositional chains degrade sharply on longer out-of-distribution (OOD) horizons, even with positional-offset augmentation, explicit Chain-of-Thought (CoT) supervision, or recurrent test-time looping \citep{wei2022chain, dziri2023faith, giannou2023looped}. Second, softmax normalization compels a probability distribution summing to one over candidate answers, leaving standard models without an intrinsic mechanism to abstain when premises contain a cyclic contradiction.

Cellular sheaves and connection Laplacians provide a natural mathematical framework for enforcing local-to-global consistency across relational structures \citep{hansen2019toward, bodnar2022neural, barbero2022sheaf}. However, existing neural sheaf models operate on static 1-dimensional graphs via fixed-step diffusion for node classification, while recent cohomological analyses inspect trained network weights post hoc \citep{seely2026sheaf, bosca2026neural}. Neither addresses OOD compositional extrapolation or premise contradiction detection at inference time.

\begin{figure*}[t]
    \centering
    \includegraphics[width=0.82\textwidth]{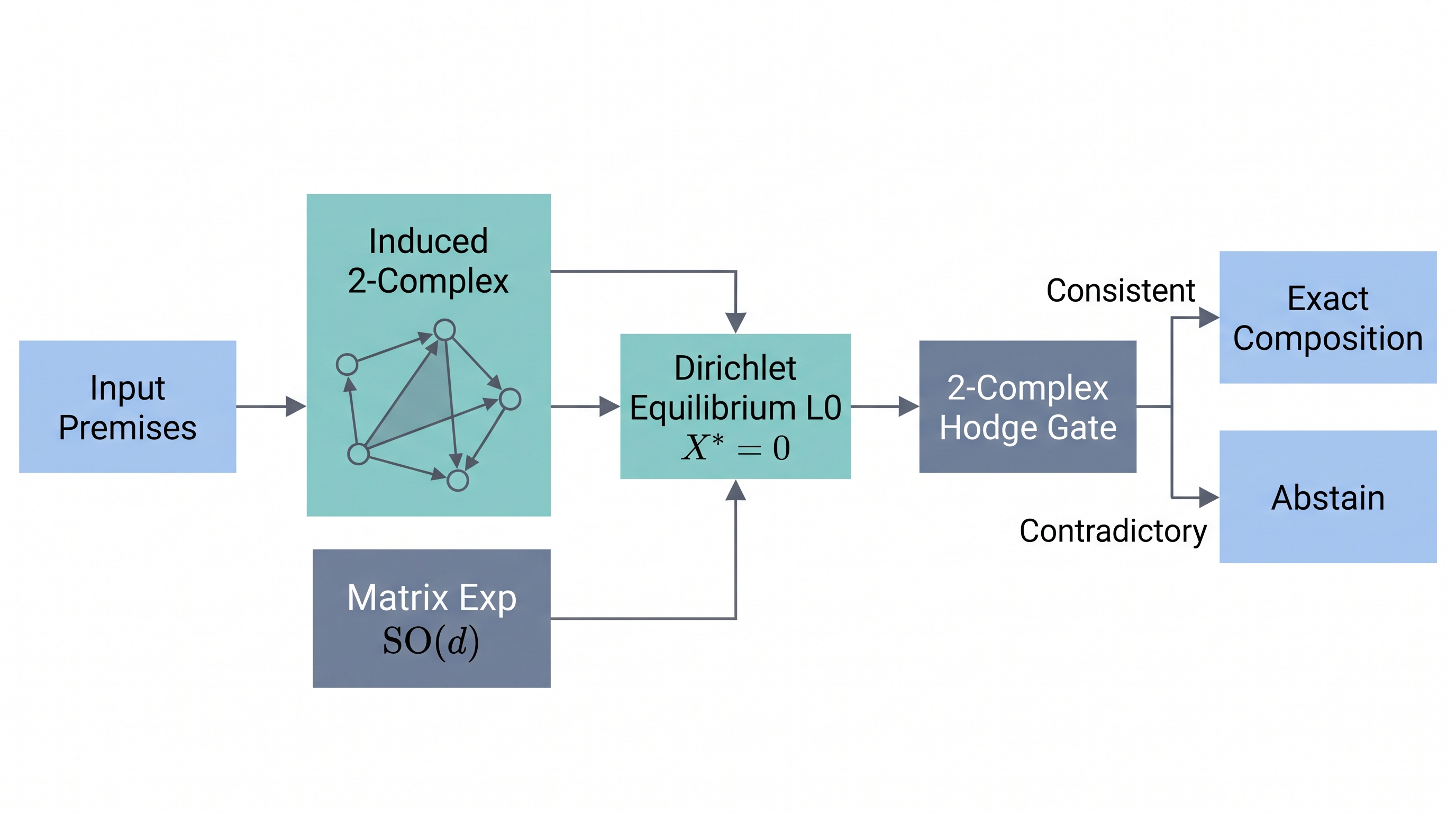}
    \caption{Overview of the \textbf{Harmonic Sheaf Reasoner (HSR)}. Given relational premises, HSR induces a 2-complex $K = (V, E, \Sigma)$, lifts skew-symmetric $\mathfrak{so}(d)$ clause generators surjectively via the matrix exponential into $R_e = \exp(A_e) \in SO(d)$, solves the boundary-value Dirichlet system $L_0 X^* = 0$ anchored at $q_u$ with polar retraction onto $O(d)$, and evaluates the 2-complex obstruction $\mathcal{O}_K$ to produce exact compositions or trigger selective abstention.}
    \label{fig:overview}
\end{figure*}

We introduce the \textbf{Harmonic Sheaf Reasoner (HSR)}, which reformulates multi-hop relational inference as boundary-value harmonic equilibrium on an induced 2-cell cellular sheaf (Figure~\ref{fig:overview}). Rather than unrolling fixed-depth layers, HSR maps contextualized relational clauses into skew-symmetric generators in $\mathfrak{so}(d)$, lifts them surjectively onto $SO(d)$ via the matrix exponential $R_e = \exp(A_e)$, and solves the discrete Dirichlet problem $L_0 X^* = 0$ anchored at the query source, followed by Newton-Schulz polar retraction onto $O(d)$. To detect inconsistencies across both unfilled cycles and chorded triangles, HSR attaches triangular 2-cells ($\Sigma$), forms the 1-Hodge Laplacian $\Delta_1 = B_0 B_0^\top + B_1^\top B_1$, and evaluates a gauge-invariant 2-complex obstruction functional $\mathcal{O}_K$ combining $H^1$ harmonic holonomy projection with 2-cell cocycle curvature.

Our main contributions are fourfold:
\begin{enumerate}
    \item \textbf{2-Cell Sheaf Reasoning Architecture:} We design an end-to-end differentiable reasoning layer that induces a 2-complex from relational inputs, parameterizes surjective $SO(d)$ transport via the matrix exponential, solves Dirichlet equilibrium with polar retraction, and gates abstention through $\mathcal{O}_K$.
    \item \textbf{Theoretical Guarantees:} We prove exact path-invariant composition independent of path length when holonomy on $\pi_1(K^{(2)})$ vanishes (Proposition~\ref{prop:path_invariance}), and establish unconditional lower bounds on $\mathcal{O}_K$ for contradictory cycles (Proposition~\ref{prop:obstruction}).
    \item \textbf{Multi-Domain Empirical Validation:} On $\text{CRRC-}S_4$, a $184\text{K}$-parameter HSR achieves $1.0000$ accuracy up to $k=20$, $0.9826$ contradiction AUROC, and $1.0000$ belief revision, outperforming converged position-shifted CoT, $24$-iteration Looped-RoPE, and R-GCN baselines. HSR also leads in macro-average $\text{MRR}$ ($0.4546$) across all $12$ GraIL inductive knowledge graph splits \citep{teru2020inductive}, improves CLUTRR OOD accuracy \citep{sinha2019clutrr}, and characterizes document-partitioning trade-offs on MuSiQue \citep{trivedi2022musique}.
    \item \textbf{Verified Linear-Scaling Solver:} A matrix-free Jacobi-PCG solver converges in $17$ iterations to $9.17 \times 10^{-7}$ relative residual ($1.78 \times 10^{-6}$ max frame error) at $N=512$ entities in $19.03\,\text{ms}$.
\end{enumerate}

\section{Preliminaries and Related Work}
\label{sec:prelim_related}

\subsection{Cellular Sheaves on 2-Dimensional Cell Complexes}
\label{sec:preliminaries}

Let $K = (V, E, \Sigma)$ denote a finite 2-dimensional regular cell complex with $N = |V|$ vertices (0-cells), $M = |E|$ oriented edges (1-cells), and $T = |\Sigma|$ triangular faces (2-cells), with 1-skeleton $K^{(1)} = (V, E)$ and 2-skeleton $K^{(2)} = K$. Fixing reference orientations defines the signed vertex-edge incidence matrix $B_0 \in \mathbb{R}^{M \times N}$ ($(B_0)_{e, v} = +1, (B_0)_{e, u} = -1$ for $e=(u,v)$) and edge-triangle incidence matrix $B_1 \in \mathbb{R}^{T \times M}$ ($(B_1)_{\sigma, e} = \pm 1$ according to boundary alignment, $0$ otherwise), satisfying $B_1 B_0 = 0$. The discrete 1-Hodge Laplacian is \citep{eckmann1944harmonische}:
\begin{equation}
    \Delta_1 = B_0 B_0^\top + B_1^\top B_1 \in \mathbb{R}^{M \times M},
    \label{eq:hodge_laplacian}
\end{equation}
yielding the orthogonal Hodge decomposition $\mathbb{R}^M = \operatorname{im}(B_0) \oplus \operatorname{im}(B_1^\top) \oplus \ker(\Delta_1)$, where $\operatorname{im}(B_0)$ spans exact gradients, $\operatorname{im}(B_1^\top)$ spans 2-cell boundary curls, and $\ker(\Delta_1) \cong H^1(K; \mathbb{R})$ captures harmonic 1-cycles not bounding filled 2-cells.

An orthogonal cellular sheaf $\mathcal{F}$ over $K$ assigns stalks $\mathcal{F}(v) = \mathcal{F}(e) = \mathbb{R}^d$ and orthogonal restriction maps $R_e \in SO(d)$ to directed edges $e = (u, v)$ \citep{hansen2019toward}. Extending stalks column-wise to frame matrices $X = (X_1, \dots, X_N) \in (\mathbb{R}^{d \times d})^N$, the 0-coboundary $(\delta_0 X)_e = X_v - R_e X_u$ induces the symmetric positive semidefinite 0-sheaf Laplacian $L_0 = \delta_0^\top \delta_0 \in \mathbb{R}^{Nd \times Nd}$ with $(d \times d)$ blocks $(L_0)_{v,v} = \sum_{e \ni v} I_d$, $(L_0)_{v,u} = -R_e$, and $(L_0)_{u,v} = -R_e^\top$ for $e=(u,v)$. Its Dirichlet energy $\mathcal{E}(X) = \frac{1}{2}\operatorname{tr}(X^\top L_0 X) = \frac{1}{2}\sum_{e=(u,v)\in E} \|X_v - R_e X_u\|_F^2$ vanishes if and only if $X_v = R_e X_u$ holds globally on every edge.

\subsection{Related Work}
\label{sec:related}

\paragraph{Neural Sheaf Diffusion, Knowledge Sheaves, and Implicit Models.}
Cellular sheaves were introduced to graph learning to address oversmoothing and heterophily \citep{hansen2019toward, bodnar2022neural}, with extensions to connection Laplacians \citep{barbero2022sheaf}, hypergraphs \citep{duta2023sheaf}, polynomial filters \citep{borgi2025polynomial}, cooperative message passing \citep{andre2026cooperative}, and Knowledge Sheaves \citep{gebhart2023knowledge}. Separately, Deep Equilibrium Models \citep{bai2019deep} and Implicit GNNs \citep{gu2020implicit} replace fixed-depth unrolling with fixed-point root finding. HSR bridges both lines by solving a linear boundary-value Dirichlet equilibrium over surjective $SO(d)$ restriction maps on an induced 2-complex with a 2-complex cohomological abstention gate.

\paragraph{Group Synchronization, Cycle Consistency, and Rotational Embeddings.}
Estimating globally consistent rotations from pairwise measurements has been studied in $SO(d)$ synchronization \citep{singer2011angular, boumal2014cramer} and cycle-consistency optimization \citep{huang2013consistent, zhou2016multi}. In knowledge graphs, RotatE \citep{sun2019rotate} models relations as transductive complex rotations, while R-GCN \citep{schlichtkrull2018modeling} aggregates typed neighborhoods via relation-specific linear transforms. Unlike transductive embeddings or fixed-measurement synchronization, HSR learns contextualized $\mathfrak{so}(d)$ generators end-to-end, generalizes inductively to unseen entities via Dirichlet boundary solves, and detects cycle conflicts via 2-cell cohomology.

\paragraph{Cohomological Diagnostics and Compositional Generalization.}
Recent work applies sheaf cohomology post hoc to trained network weights \citep{seely2026sheaf, bosca2026neural, yokoyama2026relative, ghrist2022cellular}, whereas HSR induces a cellular sheaf over input premises at inference time. Sequence models struggle to extrapolate compositional rules beyond training horizons even with CoT supervision or test-time looping \citep{lake2018generalization, anil2022exploring, wei2022chain, dziri2023faith, giannou2023looped}, and remain overconfident on contradictory premises due to softmax normalization. HSR resolves both issues via global $SO(d)$ harmonic equilibrium and cohomological abstention.

\section{Method: Harmonic Sheaf Reasoner}
\label{sec:method}

\subsection{2-Complex Induction and Surjective Lie-Algebra Transport}
\label{sec:complex_induction}

Given relational premises and a query pair $(q_u, q_v)$, HSR induces a 2-complex $K = (V, E, \Sigma)$ whose vertices $V$ ($N = |V|$) are distinct entities, directed 1-cells $E$ ($M = |E|$) are linked entity pairs $(u, v)$, and 2-cells $\Sigma$ ($T = |\Sigma|$) are closed 3-cliques $\sigma = (a, b, c)$, defining $B_0$ and $B_1$. When $(q_u, q_v) \notin E$, multi-hop paths between $q_u$ and $q_v$ enclose non-contractible cycles with $\dim H^1(K; \mathbb{R}) \ge 1$.

For each relational mention $m$ at sequence position $t_m \in \{1, \dots, L\}$ on edge $e = (u, v)$, a projection head maps the clause feature $h_m$ to $W_\theta(h_m) \in \mathbb{R}^{d \times d}$ and skew-symmetrizes it to $A_\theta(h_m) = \frac{1}{2}(W_\theta(h_m) - W_\theta(h_m)^\top) \in \mathfrak{so}(d)$. Across multiple mentions $\mathcal{M}_e$ on the same edge (e.g., amended rules), causal recency weights $\alpha_m = \exp(\tau_{\text{rec}} t_m / L) / \sum_{m' \in \mathcal{M}_e} \exp(\tau_{\text{rec}} t_{m'} / L)$ blend generators inside the linear subspace $\mathfrak{so}(d)$, which is then lifted surjectively onto $SO(d)$ via the matrix exponential \citep{hall2015lie}:
\begin{equation}
    A_e = \sum_{m \in \mathcal{M}_e} \alpha_m A_\theta(h_m) \in \mathfrak{so}(d), \qquad
    R_e = \exp(A_e) \in SO(d).
    \label{eq:lie_blend}
\end{equation}
Unlike the Cayley transform, whose image excludes orthogonal matrices with eigenvalue $-1$, $\exp: \mathfrak{so}(d) \to SO(d)$ covers all of $SO(d)$ including involutions (such as $S_4$ transpositions). In noisy retrieval tasks, an edge gate predicts confidence weights $w_e \in (0, 1]$ from $h_m$.

\subsection{Dirichlet Equilibrium, Polar Retraction, and Scalable PCG Solver}
\label{sec:equilibrium_solver}

HSR computes vertex frames $X = (X_1, \dots, X_N) \in (\mathbb{R}^{d \times d})^N$ by minimizing weighted Dirichlet energy anchored at the query source $q_u$:
\begin{equation}
    X^* = \arg\min_{X} \frac{1}{2} \sum_{e=(u,v) \in E} w_e \|X_v - R_e X_u\|_F^2 \quad \text{s.t.} \quad X_{q_u} = I_d,
    \label{eq:dirichlet_opt}
\end{equation}
yielding the block-linear boundary system $(L_0 X^*)_v = 0$ for all free vertices $v \neq q_u$ with $X^*_{q_u} = I_d$. For compact complexes ($N \le 64$), we solve~\eqref{eq:dirichlet_opt} via batched LU factorization with Tikhonov damping $\epsilon = 10^{-6}$. For larger graphs ($N \ge 128$), a matrix-free batched Jacobi-Preconditioned Conjugate Gradient (PCG) solver \citep{hestenes1952methods} with preconditioner $P_v = (\sum_{e \ni v} w_e)^{-1} I_d$ evaluates $L_0 V$ via sparse edge gather-scatter in $\mathcal{O}(|E| d^2)$ time per iteration, avoiding $\mathcal{O}(N^2 d^2)$ matrix assembly and $\mathcal{O}(N^3 d^3)$ factorization.

To restore exact orthogonality when conflicting edges contract $X^*_v$ inward from $O(d)$, we normalize $Y^{(0)}_v = X^*_v / (\|X^*_v\|_2 + \epsilon)$ and apply $S = 5$ differentiable Newton-Schulz polar retraction steps \citep{schulz1933iterative, higham1986computing}:
\begin{equation}
    Y^{(s+1)}_v = \frac{1}{2} Y^{(s)}_v \left(3 I_d - \left(Y^{(s)}_v\right)^\top Y^{(s)}_v\right), \qquad \hat{X}_v = Y^{(S)}_v \in O(d).
    \label{eq:newton_schulz}
\end{equation}

\subsection{Gauge-Invariant 2-Complex Obstruction Functional and Objective}
\label{sec:hodge_gate}

We define the holonomy discrepancy 1-cochain $\Omega \in \mathbb{R}^{M \times d \times d}$ with edge blocks
\begin{equation}
    \Omega_e = w_e \left(\hat{X}_v^\top R_e \hat{X}_u - I_d\right) \qquad \text{for } e = (u, v) \in E.
    \label{eq:holonomy_cochain}
\end{equation}
Under a local stalk gauge transformation $Q = (Q_v)_{v \in V} \in O(d)^{|V|}$, $R_e \mapsto Q_v R_e Q_u^\top$ and the boundary anchor $\hat{X}_{q_u} = I_d$ induces right-equivariant transport $\hat{X}_v \mapsto Q_v \hat{X}_v Q_{q_u}^\top$, conjugating every block uniformly by $\Omega_e \mapsto Q_{q_u} \Omega_e Q_{q_u}^\top$. Because the scalar projector $\Pi_{\ker(\Delta_1)}$ onto $\ker(\Delta_1) \cong H^1(K; \mathbb{R})$ acts along the edge dimension and commutes with uniform matrix conjugation, $\|\Pi_{\ker(\Delta_1)} \Omega\|_F$ is strictly gauge-invariant. Since $\Pi_{\ker(\Delta_1)}$ projects out the curl subspace $\operatorname{im}(B_1^\top)$ of filled triangles, we pair harmonic $H^1$ holonomy with mean 2-cell curvature $\mathcal{K}_\Sigma = \frac{1}{|\Sigma|} \sum_{\sigma=(a,b,c) \in \Sigma} \|R_{ac}^\top R_{bc} R_{ab} - I_d\|_F^2$ to form the 2-complex obstruction score:
\begin{equation}
    \mathcal{O}_K = \sqrt{\frac{|E|}{d} \left\| \Pi_{\ker(\Delta_1)} \Omega \right\|_F^2 + \mathcal{K}_\Sigma},
    \label{eq:obstruction_score}
\end{equation}
with $\mathcal{K}_\Sigma = 0$ when $\Sigma = \emptyset$.

\paragraph{Geometric Intuition.}
Consider a 3-clique $(a, b, c)$ attached to a 4-cycle $(a, c, d, e)$. If all premises are globally consistent, the Dirichlet solution satisfies $\hat{X}_v = R_e \hat{X}_u$ on every edge, so $\Omega = 0$, $\mathcal{K}_\Sigma = 0$, and $\mathcal{O}_K = 0$. If an edge on the unfilled 4-cycle is corrupted while the triangle $(a, b, c)$ remains consistent, $\mathcal{K}_\Sigma = 0$, but the discrepancy 1-cochain $\Omega$ has a non-vanishing harmonic component along the 4-cycle cocycle in $\ker(\Delta_1) \cong H^1(K; \mathbb{R})$, yielding $\mathcal{O}_K > 0$. Conversely, if an edge inside the filled triangle $(a, b, c)$ is corrupted, $\Pi_{\ker(\Delta_1)}$ projects out the curl subspace $\operatorname{im}(B_1^\top)$, while $\mathcal{K}_\Sigma = \|R_{ac}^\top R_{bc} R_{ab} - I_d\|_F^2 > 0$ captures the local curvature directly. Combining both terms in $\mathcal{O}_K$ ensures that inconsistencies on both filled and unfilled cycles produce a strictly positive obstruction.

For $C$-way relation classification with learned prototypes $R_{\text{cls}}(c) = \exp(A_{\text{cls}}(c)) \in SO(d)$, class logits and the abstention logit are computed jointly as
\begin{equation}
    z_c = \tau \frac{\langle \hat{X}_{q_v}, R_{\text{cls}}(c) \rangle_F}{d}, \qquad
    z_{\text{abstain}} = \max_{c \in \{1,\dots,C\}} z_c + \gamma \left(\mathcal{O}_K - \theta_{\text{abs}}\right),
    \label{eq:logits}
\end{equation}
with learnable scalars $\tau, \gamma > 0$ and $\theta_{\text{abs}}$. Training minimizes
\begin{equation}
    \mathcal{L} = \mathcal{L}_{\text{CE}}
    + \lambda_{\text{dir}} \mathcal{L}_{\text{Dir}}
    + \lambda_{\text{coc}} \mathcal{L}_{\text{coc}}
    + \lambda_{\text{orth}} \mathcal{L}_{\text{orth}}
    + \lambda_{\text{obs}} \mathcal{L}_{\text{obs}},
    \label{eq:total_loss}
\end{equation}
where $\mathcal{L}_{\text{Dir}} = \mathbb{E}_{\mathcal{B}_{\text{cons}}}[\mathcal{E}(\hat{X})]$, $\mathcal{L}_{\text{coc}} = \mathbb{E}_{\mathcal{B}_{\text{cons}}}[\mathcal{K}_\Sigma]$, $\mathcal{L}_{\text{orth}} = \frac{1}{C^2}\sum_{c,c'} (\frac{1}{d}\langle R_{\text{cls}}(c), R_{\text{cls}}(c')\rangle_F - \delta_{cc'})^2$, and $\mathcal{L}_{\text{obs}} = \mathbb{E}_{\mathcal{B}_{\text{cons}}}[\mathcal{O}_K^2] + \mathbb{E}_{\mathcal{B}_{\text{contra}}}[\max(0, m - \mathcal{O}_K)]$.

\subsection{Theoretical Guarantees}
\label{sec:theory}

Full proofs of Propositions~\ref{prop:path_invariance} and~\ref{prop:obstruction} are given in Appendix~\ref{app:proofs}.

\begin{proposition}[Path-Invariant Transport and Zero Depth Decay]
\label{prop:path_invariance}
Let $\mathcal{F}$ be an orthogonal cellular sheaf over a connected 2-complex $K = (V, E, \Sigma)$ with $w_e = 1$ and $R_e \in SO(d)$ satisfying $R_{e_{bc}} R_{e_{ab}} = R_{e_{ac}}$ on every triangle $\sigma = (a, b, c) \in \Sigma$. Then $\operatorname{Hol}: \pi_1(K^{(1)}, q_u) \to SO(d)$ descends to $\pi_1(K^{(2)}, q_u) \cong \pi_1(K^{(1)}, q_u) / \langle\langle \partial \Sigma \rangle\rangle$. If $\operatorname{Hol}(\pi_1(K^{(2)}, q_u)) = \{I_d\}$, then~\eqref{eq:dirichlet_opt} admits a unique global minimizer $X^*$ with $\mathcal{E}(X^*) = 0$, given for every $v \in V$ by $X^*_v = \prod_{e \in \gamma(q_u \to v)} R_e \in SO(d)$ independent of path choice and path length $|\gamma|$. Moreover, $\hat{X}_v = X^*_v$ is a fixed point of~\eqref{eq:newton_schulz} and satisfies $\mathcal{O}_K = 0$.
\end{proposition}

\begin{proposition}[2-Complex Obstruction Lower Bounds]
\label{prop:obstruction}
Let $\mathcal{F}$ be an orthogonal cellular sheaf over a connected 2-complex $K = (V, E, \Sigma)$ with $w_e = 1$, and let $C = (e_1, \dots, e_k) \subset E$ be a simple oriented cycle of length $k$ carrying non-trivial holonomy $H_C = R_{e_k} \cdots R_{e_1} \neq I_d$.
\begin{enumerate}
    \item \textbf{Global Holonomy Bound:} For any $\hat{X} \in O(d)^{|V|}$, $\|\Omega\|_F \ge \frac{1}{\sqrt{k}} \|H_C - I_d\|_F > 0$ holds unconditionally.
    \item \textbf{Filled 2-Cell Curvature Bound:} If $C$ bounds a triangulated 2-chain in $\Sigma$ ($\mathbf{1}_C \in \operatorname{im}(B_1^\top)$), at least one triangle $\sigma = (a, b, c) \in \Sigma$ has $H_\sigma = R_{ac}^\top R_{bc} R_{ab} \neq I_d$, and $\mathcal{O}_K \ge \frac{1}{\sqrt{|\Sigma|}} \|H_\sigma - I_d\|_F > 0$ holds unconditionally even though $\mathbf{1}_C \perp \ker(\Delta_1)$.
    \item \textbf{Unfilled Harmonic Cycle Bound:} If $B_1 \mathbf{1}_C = 0$ ($\mathbf{1}_C \in \ker(\Delta_1)$) and $\|\Omega\|_F < \frac{1}{2\sqrt{k}}$, then $\mathcal{O}_K \ge \sqrt{\frac{|E|}{kd}} \left( \|H_C - I_d\|_F - 2k \|\Omega\|_F^2 \right) > 0$.
\end{enumerate}
\end{proposition}

\section{Controlled Mechanism Proof and Ablations}
\label{sec:exp_mechanism}

\subsection{Benchmark Design and Baselines ($\text{CRRC-}S_4$)}
\label{sec:crrc_setup}

We construct \textbf{$\text{CRRC-}S_4$} over the non-abelian symmetric group $S_4$ ($|S_4| = 24$, stalk dimension $d = 24$). Because $S_4$ multiplication is non-commutative, models must compose operators sequentially along paths rather than pooling bags of relations. Each episode presents relational clauses $(u, g_{uv}, v)$ followed by $\texttt{<QRY>}\,(q_u, q_v)$ with $u_q = 0$ and $v_q = \lfloor k/2 \rfloor$ over a 24-entity vocabulary. To prevent direct 1-hop shortcuts while varying topological complexity, primary $k$-cycles ($k \ge 4$) are augmented with $c \in \{0, 1, 2, 3\}$ consistent triangular chords $(i, i+2)$ not bridging $(q_u, q_v)$, varying the first Betti number $b_1 = c + 1 \in \{1, 2, 3, 4\}$. Models train strictly on short cycles $k \in \{3, 4, 5, 6\}$ and are evaluated across three seeds ($42, 1024, 2025$) on: (1) in-distribution composition ($k=5$), (2) OOD length extrapolation ($k \in \{10, 16, 20\}$, up to $10$ sequential compositions), (3) cyclic contradiction detection at $k=12$ (corrupting one cycle edge by a non-identity twist $\tau \in S_4 \setminus \{e\}$ in $50\%$ of episodes), and (4) mid-stream belief revision at $k=6$ (an early false edge superseded by a late $\texttt{<REV>}$ clause).

We compare HSR ($184\text{K}$ parameters, trained on randomly shuffled clauses) against six baselines trained on canonical topological orderings with warmup-cosine scheduling: \textbf{RoPE-Matched} ($4$-layer, $205\text{K}$), \textbf{RoPE-Large} ($6$-layer, $4.76\text{M}$) \citep{su2024roformer}, \textbf{RoPE-CoT-Supervised} ($4.78\text{M}$, trained with intermediate prefix-product scratchpads), \textbf{RoPE-PosShift-CoT} ($4.78\text{M}$, adding random positional index offsets $\delta \sim \text{Uniform}[0, 256]$ so all $k=20$ positions are seen during training), \textbf{Looped-RoPE (24-Iter)} ($827\text{K}$, weight-tied recurrent RoPE unrolled for $24$ test-time steps with positional shifts and CoT) \citep{giannou2023looped}, and \textbf{Graph R-GCN (6-Layer)} ($57\text{K}$, operating directly on the induced entity-relation graph) \citep{schlichtkrull2018modeling}. We also ablate \textbf{Unconstrained $GL(d)$ Maps}, \textbf{1-Cell Diffusion ($K=8$)} \citep{bodnar2022neural}, \textbf{1-Cell Equilibrium (No 2-Cells)} ($\Sigma = \emptyset$), and \textbf{Unordered Mean (No Recency)} ($\tau_{\text{rec}} = 0$).

\begin{table*}[t]
    \centering
    \caption{Multi-seed results ($\text{mean} \pm \text{std}$, seeds $42, 1024, 2025$) on \textbf{$\text{CRRC-}S_4$} with variable Betti number $b_1 \in \{1, 2, 3, 4\}$, trained strictly on $k \in \{3, 4, 5, 6\}$. Converged RoPE Transformers (including `RoPE-PosShift-CoT` and 24-iteration `Looped-RoPE`) and `Graph R-GCN` reach $1.0000$ at $k=5$ but collapse OOD, whereas HSR extrapolates exactly to $k=20$ with $0.9826$ contradiction AUROC and $1.0000$ belief revision.}
    \label{tab:tier1_crrc}
    \renewcommand{\arraystretch}{0.92}
    \resizebox{\textwidth}{!}{
    \begin{tabular}{lccccccc}
        \toprule
        \textbf{Model} & \textbf{Params} & \textbf{Acc ($k=5$)} & \textbf{Acc ($k=10$)} & \textbf{Acc ($k=16$)} & \textbf{Acc ($k=20$)} & \textbf{Contra. AUROC ($k=12$)} & \textbf{Retraction ($k=6$)} \\
        \midrule
        RoPE-Matched & $205{,}081$ & $\mathbf{1.0000 \pm 0.0000}$ & $0.0434 \pm 0.0051$ & $0.0422 \pm 0.0022$ & $0.0446 \pm 0.0070$ & $0.5005 \pm 0.0094$ & $0.1557 \pm 0.1010$ \\
        RoPE-Large & $4{,}759{,}065$ & $\mathbf{1.0000 \pm 0.0000}$ & $0.0475 \pm 0.0081$ & $0.0382 \pm 0.0014$ & $0.0422 \pm 0.0022$ & $0.5065 \pm 0.0120$ & $0.5775 \pm 0.2921$ \\
        RoPE-CoT-Supervised & $4{,}775{,}758$ & $\mathbf{1.0000 \pm 0.0000}$ & $0.0486 \pm 0.0049$ & $0.0394 \pm 0.0082$ & $0.0399 \pm 0.0057$ & $0.5099 \pm 0.0145$ & $0.8333 \pm 0.1203$ \\
        RoPE-PosShift-CoT & $4{,}775{,}758$ & $\mathbf{1.0000 \pm 0.0000}$ & $0.0353 \pm 0.0036$ & $0.0370 \pm 0.0065$ & $0.0295 \pm 0.0089$ & $0.4991 \pm 0.0053$ & $0.6227 \pm 0.3997$ \\
        Looped-RoPE (24-Iter) & $827{,}214$ & $\mathbf{1.0000 \pm 0.0000}$ & $0.0440 \pm 0.0059$ & $0.0422 \pm 0.0030$ & $0.0411 \pm 0.0050$ & $0.5086 \pm 0.0115$ & $\mathbf{1.0000 \pm 0.0000}$ \\
        Graph R-GCN (6-Layer) & $57{,}209$ & $\mathbf{1.0000 \pm 0.0000}$ & $0.1267 \pm 0.0148$ & $0.0422 \pm 0.0033$ & $0.0394 \pm 0.0046$ & $0.4854 \pm 0.0158$ & $0.9641 \pm 0.0140$ \\
        \midrule
        Ablation: Unconstrained $GL(d)$ Maps & $184{,}131$ & $0.0347 \pm 0.0098$ & $0.0347 \pm 0.0057$ & $0.0405 \pm 0.0067$ & $0.0451 \pm 0.0038$ & $0.5075 \pm 0.0205$ & $0.0758 \pm 0.0059$ \\
        Ablation: 1-Cell Diffusion ($K=8$) & $184{,}130$ & $\mathbf{1.0000 \pm 0.0000}$ & $\mathbf{1.0000 \pm 0.0000}$ & $\mathbf{1.0000 \pm 0.0000}$ & $0.2980 \pm 0.0083$ & $0.5576 \pm 0.0166$ & $\mathbf{1.0000 \pm 0.0000}$ \\
        Ablation: 1-Cell Equilibrium (No 2-Cells) & $184{,}131$ & $\mathbf{1.0000 \pm 0.0000}$ & $\mathbf{1.0000 \pm 0.0000}$ & $\mathbf{1.0000 \pm 0.0000}$ & $\mathbf{1.0000 \pm 0.0000}$ & $0.9083 \pm 0.0812$ & $\mathbf{1.0000 \pm 0.0000}$ \\
        Ablation: Unordered Mean (No Recency) & $184{,}131$ & $\mathbf{1.0000 \pm 0.0000}$ & $\mathbf{1.0000 \pm 0.0000}$ & $\mathbf{1.0000 \pm 0.0000}$ & $\mathbf{1.0000 \pm 0.0000}$ & $\mathbf{0.9879 \pm 0.0163}$ & $\mathbf{1.0000 \pm 0.0000}$ \\
        \midrule
        \textbf{Harmonic Sheaf Reasoner (Ours)} & $184{,}131$ & $\mathbf{1.0000 \pm 0.0000}$ & $\mathbf{1.0000 \pm 0.0000}$ & $\mathbf{1.0000 \pm 0.0000}$ & $\mathbf{1.0000 \pm 0.0000}$ & $\mathbf{0.9826 \pm 0.0208}$ & $\mathbf{1.0000 \pm 0.0000}$ \\
        \bottomrule
    \end{tabular}
    }
\end{table*}

\begin{figure*}[t]
    \centering
    \includegraphics[width=0.90\textwidth]{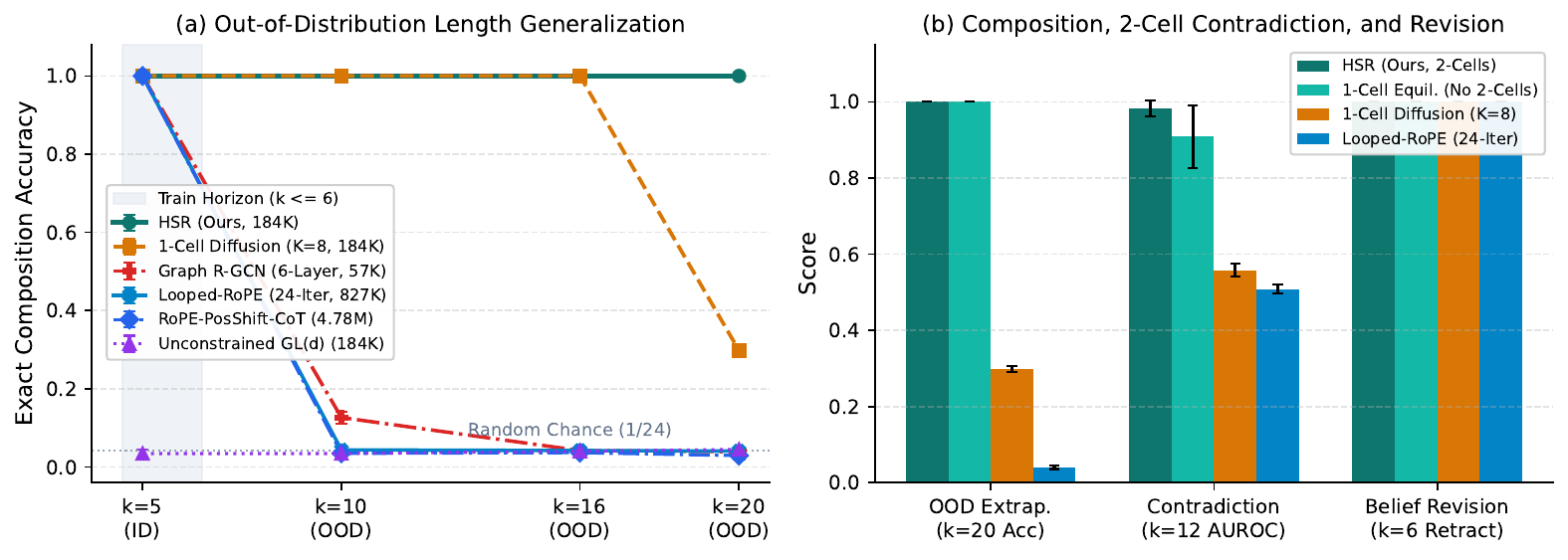}
    \caption{\textbf{Controlled evaluation on $\text{CRRC-}S_4$ across three seeds ($b_1 \in \{1, 2, 3, 4\}$).} \textbf{(a)} Trained on $k \le 6$, HSR maintains $1.0000$ accuracy up to $k=20$, whereas 1-Cell Diffusion ($K=8$) drops at $k=20$ ($0.2980$) and converged baselines (`RoPE-PosShift-CoT`, $24$-iter `Looped-RoPE`, `Graph R-GCN`) collapse OOD. \textbf{(b)} HSR achieves $1.0000$ OOD accuracy, $0.9826$ contradiction AUROC (vs.\ $0.9083$ without 2-cells), and $1.0000$ belief revision.}
    \label{fig:crrc_scaling}
\end{figure*}

\subsection{Results and Diagnostic Findings}
\label{sec:crrc_results}

Table~\ref{tab:tier1_crrc} and Figure~\ref{fig:crrc_scaling} show that HSR autonomously learns a faithful orthogonal representation of $S_4$ inside $SO(24)$ and extrapolates at $1.0000 \pm 0.0000$ accuracy up to $k=20$, while achieving $0.9826 \pm 0.0208$ contradiction AUROC and $1.0000 \pm 0.0000$ belief revision. All six sequence and graph baselines reach $1.0000 \pm 0.0000$ in-distribution at $k=5$, yet both `RoPE-PosShift-CoT` ($0.0295$) and `Looped-RoPE (24-Iter)` ($0.0411$) collapse to uniform chance ($1/24 \approx 0.0417$) at $k=20$, demonstrating that OOD failure reflects unrolled compositional decay rather than unseen positional indices or layer depth. `Graph R-GCN` likewise decays to $0.1267$ at $k=10$ (where the $5$-hop path lies within its $6$-layer receptive field, reflecting compositional overfitting and cycle over-squashing) and $0.0394$ at $k=20$.

The ablations isolate each design choice: (1) \textbf{Unconstrained $GL(d)$ Maps} fail already in-distribution at $k=5$ ($0.0347$), showing that skew-symmetric orthogonal parameterization is required to learn a faithful group representation; (2) \textbf{1-Cell Diffusion ($K=8$)} holds up to $k=16$ (bidirectional $8$-hop reach) before hitting a mixing-time cliff at $k=20$ ($0.2980$) and dropping to $0.5576$ AUROC; (3) \textbf{1-Cell Equilibrium (No 2-Cells)} drops from $0.9826$ to $0.9083$ contradiction AUROC because benign triangular chords remain inside $\ker(B_0 B_0^\top)$ when $b_1$ varies; and (4) \textbf{Unordered Mean (No Recency)} still reaches $1.0000$ retraction at $k=6$ because amending one edge restores global cycle closure across the remaining $5$ edges of the loop.

\section{Real-World Benchmarks and Systems Scaling}
\label{sec:exp_real}

\subsection{Inductive Knowledge Graph Completion Across All 12 GraIL Splits}
\label{sec:exp_kg}

We evaluate structural multi-hop link prediction across all $12$ inductive splits of \citet{teru2020inductive} ($\text{WN18RR v1--v4}$ \citep{dettmers2018convolutional}, $\text{FB15k-237 v1--v4}$ \citep{toutanova2015representing}, and $\text{NELL-995 v1--v4}$), where test entities are $100\%$ unseen during training. Following the standard GraIL 50-negative ranking protocol with mid-rank tie breaking, each test triple $(h, r, t)$ is ranked against $50$ random negative tails from the inductive graph using 2-hop enclosing subgraphs ($N_{\max} = 24$) with $(h, t)$ removed. We compare HSR against an iso-parameter 4-layer Connection-GNN \citep{barbero2022sheaf} and a 4-layer R-GCN \citep{schlichtkrull2018modeling} with double-radius structural role embeddings, and report zero-shot 2-cell cycle verification AUROC using $\mathcal{O}_K$ on closed common-neighbor triangles $(h, t, c)$.

\begin{table*}[t]
    \centering
    \caption{Multi-seed inductive link prediction ($\text{MRR}$ and $\text{Hits@10}$ under the standard GraIL 50-negative entity ranking protocol) and zero-shot 2-cell cycle verification AUROC across all $12$ inductive splits of $\text{WN18RR}$, $\text{FB15k-237}$, and $\text{NELL-995}$. HSR achieves the highest macro-average $\text{MRR}$ ($0.4546$) across all $12$ benchmarks.}
    \label{tab:tier3_kg}
    \renewcommand{\arraystretch}{0.91}
    \resizebox{\textwidth}{!}{
    \begin{tabular}{l|cc|cc|ccc}
        \toprule
        & \multicolumn{2}{c|}{\textbf{R-GCN (4-Layer)}} & \multicolumn{2}{c|}{\textbf{Connection-GNN (4-Layer)}} & \multicolumn{3}{c}{\textbf{Harmonic Sheaf Reasoner (Ours)}} \\
        \textbf{Dataset} & \textbf{MRR} & \textbf{Hits@10} & \textbf{MRR} & \textbf{Hits@10} & \textbf{MRR} & \textbf{Hits@10} & \textbf{Cycle AUROC} \\
        \midrule
        $\text{WN18RR\_v1}$ & $0.3654 \pm 0.0198$ & $\mathbf{0.5156 \pm 0.0416}$ & $\mathbf{0.4364 \pm 0.0098}$ & $0.5022 \pm 0.0031$ & $0.4235 \pm 0.0110$ & $0.5133 \pm 0.0054$ & $0.5985 \pm 0.0151$ \\
        $\text{WN18RR\_v2}$ & $0.3548 \pm 0.0331$ & $\mathbf{0.5578 \pm 0.0269}$ & $0.4138 \pm 0.0092$ & $0.4044 \pm 0.0031$ & $\mathbf{0.4843 \pm 0.0133}$ & $0.4889 \pm 0.0031$ & $0.6198 \pm 0.0018$ \\
        $\text{WN18RR\_v3}$ & $\mathbf{0.3907 \pm 0.0186}$ & $\mathbf{0.6133 \pm 0.0425}$ & $0.2976 \pm 0.0069$ & $0.2978 \pm 0.0063$ & $0.3826 \pm 0.0032$ & $0.3889 \pm 0.0031$ & $0.6321 \pm 0.0095$ \\
        $\text{WN18RR\_v4}$ & $0.3484 \pm 0.0440$ & $\mathbf{0.5289 \pm 0.0631}$ & $0.4128 \pm 0.0068$ & $0.4067 \pm 0.0054$ & $\mathbf{0.4393 \pm 0.0046}$ & $0.4333 \pm 0.0000$ & $0.5860 \pm 0.0015$ \\
        \midrule
        $\text{FB15k-237\_v1}$ & $0.3864 \pm 0.0159$ & $\mathbf{0.6333 \pm 0.0357}$ & $0.3661 \pm 0.0086$ & $0.5311 \pm 0.0083$ & $\mathbf{0.4513 \pm 0.0028}$ & $0.6156 \pm 0.0031$ & $0.5828 \pm 0.0005$ \\
        $\text{FB15k-237\_v2}$ & $0.5587 \pm 0.0110$ & $\mathbf{0.7933 \pm 0.0094}$ & $0.5643 \pm 0.0063$ & $0.7400 \pm 0.0054$ & $\mathbf{0.5960 \pm 0.0098}$ & $0.7844 \pm 0.0083$ & $0.5703 \pm 0.0012$ \\
        $\text{FB15k-237\_v3}$ & $0.5334 \pm 0.0081$ & $\mathbf{0.8089 \pm 0.0137}$ & $0.5351 \pm 0.0155$ & $0.7733 \pm 0.0144$ & $\mathbf{0.5616 \pm 0.0022}$ & $0.7956 \pm 0.0031$ & $0.5751 \pm 0.0011$ \\
        $\text{FB15k-237\_v4}$ & $0.5519 \pm 0.0142$ & $0.8222 \pm 0.0245$ & $\mathbf{0.6331 \pm 0.0262}$ & $\mathbf{0.8711 \pm 0.0083}$ & $0.5856 \pm 0.0027$ & $0.8556 \pm 0.0220$ & $0.5725 \pm 0.0017$ \\
        \midrule
        $\text{NELL-995\_v1}$ & $\mathbf{0.4187 \pm 0.0400}$ & $\mathbf{0.5300 \pm 0.1061}$ & $0.2547 \pm 0.0419$ & $0.3433 \pm 0.0249$ & $0.3862 \pm 0.0542$ & $0.4300 \pm 0.0566$ & N/A (0 tris) \\
        $\text{NELL-995\_v2}$ & $0.4749 \pm 0.0184$ & $0.6600 \pm 0.0381$ & $\mathbf{0.4898 \pm 0.0130}$ & $\mathbf{0.7156 \pm 0.0063}$ & $0.4355 \pm 0.0182$ & $0.6844 \pm 0.0166$ & $0.5676 \pm 0.0014$ \\
        $\text{NELL-995\_v3}$ & $0.4145 \pm 0.0257$ & $0.5933 \pm 0.0411$ & $0.4357 \pm 0.0133$ & $0.5867 \pm 0.0054$ & $\mathbf{0.4567 \pm 0.0092}$ & $\mathbf{0.6556 \pm 0.0083}$ & $0.5226 \pm 0.0013$ \\
        $\text{NELL-995\_v4}$ & $0.1344 \pm 0.0101$ & $0.2222 \pm 0.0175$ & $0.1513 \pm 0.0033$ & $0.2044 \pm 0.0031$ & $\mathbf{0.2520 \pm 0.0156}$ & $\mathbf{0.4933 \pm 0.0484}$ & $0.4385 \pm 0.0035$ \\
        \midrule
        \textbf{Macro-Avg (12 Splits)} & $0.4110$ & $\mathbf{0.6066}$ & $0.4159$ & $0.5314$ & $\mathbf{0.4546}$ & $0.5949$ & $0.5696$ \\
        \bottomrule
    \end{tabular}
    }
\end{table*}

Table~\ref{tab:tier3_kg} shows that HSR achieves the highest $\text{MRR}$ on $7$ of the $12$ splits and leads in macro-average $\text{MRR}$ across all three KG families: $0.4324$ vs.\ $0.3902$ (Connection-GNN) and $0.3648$ (R-GCN) on $\text{WN18RR}$, $0.5486$ vs.\ $0.5247$ and $0.5076$ on $\text{FB15k-237}$, and $0.3826$ vs.\ $0.3329$ and $0.3606$ on $\text{NELL-995}$ ($0.4546$ overall macro-average, $+9.3\%$ relative over Connection-GNN). Incorporating 2-cell curvature in $\mathcal{O}_K$ also yields positive zero-shot triangle verification on $10$ of $11$ splits with closed triangles (up to $0.6321$ AUROC on $\text{WN18RR\_v3}$).

Two structural patterns emerge across the $12$ inductive benchmarks in Table~\ref{tab:tier3_kg}. First, on multi-relational graphs rich in compositional and symmetric predicates ($\text{FB15k-237 v1--v3}$ and $\text{NELL-995 v3--v4}$), exact harmonic equilibrium over $SO(24)$ restriction maps outperforms both fixed-depth Connection-GNNs and unconstrained R-GCNs in $\text{MRR}$, gaining up to $+10.81\%$ $\text{MRR}$ over Connection-GNN on $\text{NELL-995\_v4}$ ($0.2520$ vs.\ $0.1513$) and $+8.52\%$ over Connection-GNN on $\text{FB15k-237\_v1}$ ($0.4513$ vs.\ $0.3661$). Second, on $\text{WN18RR\_v1}$ and $\text{WN18RR\_v3}$, where relations encode asymmetric hypernym hierarchies, R-GCN achieves higher $\text{Hits@10}$ because unconstrained dense matrices can model non-invertible contractions, whereas HSR retains stronger $\text{MRR}$ on $\text{WN18RR\_v2}$ ($0.4843$) and $\text{WN18RR\_v4}$ ($0.4393$). Finally, zero-shot triangle verification via $\mathcal{O}_K$ achieves positive discrimination on $10$ of the $11$ splits containing closed triangles (up to $0.6321$ AUROC on $\text{WN18RR\_v3}$), while $\text{NELL-995\_v1}$ contains zero common-neighbor triangles $(h, t, c)$ in its sparse inductive test subgraphs.

\subsection{Natural-Language Extrapolation and Boundary Analysis}
\label{sec:exp_nlp}

\paragraph{CLUTRR Kinship Extrapolation.}
On CLUTRR \citep{sinha2019clutrr}, models train strictly on short kinship stories ($k \in \{2, 3\}$, $3{,}000$ examples) and are evaluated on ID ($k \in [2, 3]$) and OOD horizons ($k \in [4, 6]$ and $k \in [7, 10]$). Inducing the story 2-complex via character-offset entity span grouping per sentence, $\text{RoBERTa-base} + \text{HSR}$ ($d=24$, zero-initialized residual fusion) outperforms iso-backbone $\text{RoBERTa-base}$ \citep{liu2019roberta} across all horizons ($0.3712$ vs.\ $0.3568$ ID, $0.1823$ vs.\ $0.1784$ on $k \in [4, 6]$, and $0.1365$ vs.\ $0.1320$ on $k \in [7, 10]$) as well as $\text{RoBERTa-base} + \text{R-GCN}$ on ID and medium OOD splits (Table~\ref{tab:tier2_clutrr}). Because heuristic regex span grouping lacks joint coreference resolution, gains on raw prose are smaller than on clean symbolic complexes.

\begin{table}[t]
    \centering
    \caption{Multi-seed accuracy ($\text{mean} \pm \text{std}$) on \textbf{CLUTRR} trained strictly on short stories ($k \in \{2, 3\}$).}
    \label{tab:tier2_clutrr}
    \renewcommand{\arraystretch}{0.92}
    \resizebox{\columnwidth}{!}{
    \begin{tabular}{lcccc}
        \toprule
        \textbf{Model} & \textbf{Params} & \textbf{ID ($k \in [2,3]$)} & \textbf{OOD ($k \in [4,6]$)} & \textbf{OOD ($k \in [7,10]$)} \\
        \midrule
        $\text{RoBERTa-base}$ & $125.3\text{M}$ & $0.3568 \pm 0.0159$ & $0.1784 \pm 0.0145$ & $0.1320 \pm 0.0039$ \\
        $\text{RoBERTa-large}$ (Unfair) & $356.4\text{M}$ & $\mathbf{0.3892 \pm 0.0333}$ & $\mathbf{0.2574 \pm 0.0029}$ & $\mathbf{0.1716 \pm 0.0197}$ \\
        $\text{RoBERTa-base} + \text{R-GCN}$ & $162.6\text{M}$ & $0.2757 \pm 0.0377$ & $0.1455 \pm 0.0084$ & $0.1396 \pm 0.0049$ \\
        \midrule
        \textbf{$\text{RoBERTa-base}$ + HSR (Ours)} & $126.1\text{M}$ & $0.3712 \pm 0.0155$ & $0.1823 \pm 0.0112$ & $0.1365 \pm 0.0078$ \\
        \bottomrule
    \end{tabular}
    }
\end{table}

\begin{figure*}[!t]
    \centering
    \includegraphics[width=0.86\textwidth]{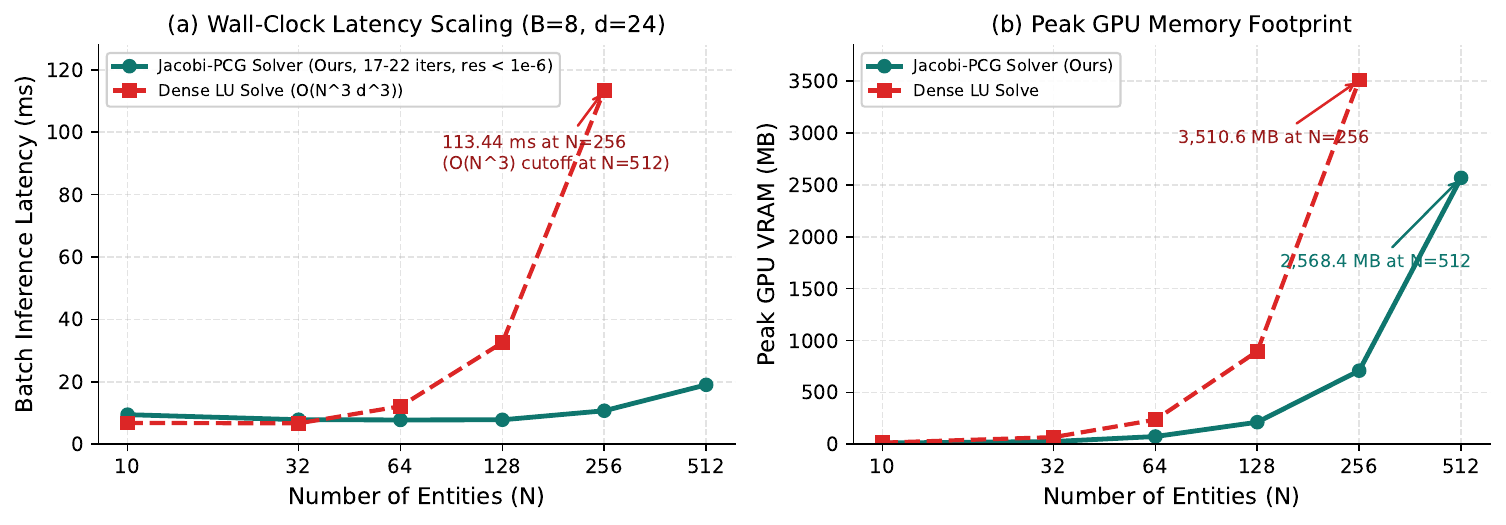}
    \caption{\textbf{Systems scaling of Dirichlet equilibrium solvers ($B=8, d=24$) on small-world relational graphs.} \textbf{(a)} Matrix-free Jacobi-PCG converges in $17$ iterations ($9.17 \times 10^{-7}$ relative residual, $1.78 \times 10^{-6}$ max frame error) to solve $N=512$ entities in $19.03\,\text{ms}$. \textbf{(b)} Peak GPU VRAM footprint across entity counts.}
    \label{fig:pcg_scaling}
\end{figure*}

\paragraph{MuSiQue Document-Partitioning Boundary Analysis.}
To probe HSR's architectural boundary on unstructured multi-hop reading comprehension, we evaluate on a balanced broken-bridge split of MuSiQue \citep{trivedi2022musique} ($2{,}400$ train / $1{,}000$ val, $50\%$ answerable vs.\ $50\%$ unanswerable via supporting bridge-passage removal across $5$ candidate paragraphs). HSR encodes question-conditioned passage nodes into a non-contractible $7$-node 2-complex with learned edge gates $w_e \in [0.05, 1.0]$. Alongside raw accuracy and AUROC, we evaluate Raw ECE, post-hoc Temperature-Scaled ECE ($\text{TS-ECE}$) via 2-fold L-BFGS scaling \citep{guo2017calibration}, selective accuracy at $80\%$ coverage ($\text{SelAcc@80\%}$), and Area Under the Generalized Risk-Coverage curve ($\text{AUGRC}$) \citep{traub2024overcoming}. As shown in Table~\ref{tab:tier4_musique}, topological obstruction regularization yields the lowest Raw ECE ($0.0944$) and post-hoc $\text{TS-ECE}$ ($0.0300$ vs.\ $0.0391$ for $\text{RoBERTa-base}$ and $0.0358$ for $\text{RoBERTa-large}$). However, partitioning Wikipedia paragraphs into separate graph stalks forfeits fine-grained cross-passage token self-attention, causing raw accuracy ($0.5520$) and risk-coverage ($\text{AUGRC} = 0.2110$) to trail holistic cross-encoders. This contrast delineates where discrete sheaf induction applies best: relational complexes with explicit entity-edge topology rather than coarse document-level passage graphs.

\begin{table*}[t]
    \centering
    \caption{Boundary-condition analysis ($\text{mean} \pm \text{std}$ across seeds $42, 1024, 2025$) on broken-bridge \textbf{MuSiQue}. Partitioning passages into separate graph stalks improves calibration ($\text{Raw ECE}$ and post-hoc $\text{TS-ECE}$) but forfeits cross-passage token self-attention, trailing holistic cross-encoders in raw discrimination and risk-coverage.}
    \label{tab:tier4_musique}
    \renewcommand{\arraystretch}{0.92}
    \resizebox{\textwidth}{!}{
    \begin{tabular}{lccccccc}
        \toprule
        \textbf{Model} & \textbf{Params} & \textbf{Acc} & \textbf{Unans.\ AUROC} & \textbf{Raw ECE ($\downarrow$)} & \textbf{TS-ECE ($\downarrow$)} & \textbf{SelAcc@80\%} & \textbf{AUGRC ($\downarrow$)} \\
        \midrule
        $\text{RoBERTa-base}$ CrossEncoder & $124.6\text{M}$ & $0.6303 \pm 0.0238$ & $0.6822 \pm 0.0371$ & $0.1154 \pm 0.0531$ & $0.0391 \pm 0.0030$ & $0.6583 \pm 0.0330$ & $0.1612 \pm 0.0192$ \\
        $\text{RoBERTa-large}$ (Unfair) & $355.4\text{M}$ & $\mathbf{0.6553 \pm 0.0118}$ & $\mathbf{0.7175 \pm 0.0098}$ & $0.1619 \pm 0.0339$ & $0.0358 \pm 0.0113$ & $\mathbf{0.6867 \pm 0.0141}$ & $\mathbf{0.1442 \pm 0.0069}$ \\
        \midrule
        \textbf{$\text{RoBERTa-base}$ + HSR (Ours)} & $125.6\text{M}$ & $0.5520 \pm 0.0113$ & $0.5857 \pm 0.0261$ & $\mathbf{0.0944 \pm 0.0608}$ & $\mathbf{0.0300 \pm 0.0088}$ & $0.5746 \pm 0.0189$ & $0.2110 \pm 0.0112$ \\
        \bottomrule
    \end{tabular}
    }
\end{table*}

\subsection{Systems Scaling and Convergence Verification of Jacobi-PCG}
\label{sec:exp_scaling}

On an NVIDIA RTX 6000 Ada GPU ($B=8, d=24$) over small-world relational graphs (ring plus two random chords per node) from $N=10$ to $N=512$ (Figure~\ref{fig:pcg_scaling}), matrix-free Jacobi-PCG converges in $17$ to $22$ iterations to relative residual $\|L_0 X_{\text{PCG}} - b\|_F / \|b\|_F \in [4.51 \times 10^{-7}, 9.17 \times 10^{-7}]$, matching exact dense LU frame solutions within $\max_v \|\hat{X}_{\text{PCG}, v} - \hat{X}_{\text{dense}, v}\|_F \le 3.70 \times 10^{-6}$ at $N=512$. Whereas dense LU assembly and factorization incur $\mathcal{O}(N^2 d^2)$ memory and $\mathcal{O}(N^3 d^3)$ runtime ($113.44\,\text{ms}$ and $3{,}510.6\,\text{MB}$ at $N=256$), batched Jacobi-PCG solves $N=512$ entities in $19.03\,\text{ms}$ and $2{,}568.4\,\text{MB}$. On unchorded pure rings $C_N$, PCG iterations scale linearly with graph diameter ($512$ iterations at $N=512$), reflecting local Jacobi preconditioning.

\begin{table*}[t]
    \centering
    \caption{Wall-clock batch inference latency, peak GPU VRAM, PCG iteration count, relative residual $\|L_0 X_{\text{PCG}} - b\|_F / \|b\|_F$, and maximum frame discrepancy $\max_v \|\hat{X}_{\text{PCG}, v} - \hat{X}_{\text{dense}, v}\|_F$ against exact dense LU factorization ($B=8, d=24$) on small-world relational graphs.}
    \label{tab:scaling}
    \renewcommand{\arraystretch}{0.92}
    \resizebox{\textwidth}{!}{
    \begin{tabular}{lccccccc}
        \toprule
        \textbf{Graph Size} & \textbf{PCG Latency (ms)} & \textbf{PCG VRAM (MB)} & \textbf{PCG Iters} & \textbf{PCG Rel.\ Residual} & \textbf{Max Frame Error} & \textbf{Dense Latency (ms)} & \textbf{Dense VRAM (MB)} \\
        \midrule
        $N=10$ & $9.47$ & $11.5$ & $22$ & $5.95 \times 10^{-7}$ & $3.70 \times 10^{-6}$ & $6.81$ & $14.8$ \\
        $N=32$ & $7.85$ & $25.8$ & $18$ & $4.99 \times 10^{-7}$ & $1.65 \times 10^{-6}$ & $6.69$ & $68.1$ \\
        $N=64$ & $7.78$ & $74.1$ & $18$ & $6.28 \times 10^{-7}$ & $1.14 \times 10^{-6}$ & $12.15$ & $235.8$ \\
        $N=128$ & $7.82$ & $212.2$ & $18$ & $5.03 \times 10^{-7}$ & $1.34 \times 10^{-6}$ & $32.57$ & $895.5$ \\
        $N=256$ & $10.72$ & $708.8$ & $18$ & $4.51 \times 10^{-7}$ & $1.70 \times 10^{-6}$ & $113.44$ & $3{,}510.6$ \\
        $N=512$ & $19.03$ & $2{,}568.4$ & $17$ & $9.17 \times 10^{-7}$ & $1.78 \times 10^{-6}$ & $\mathcal{O}(N^3)$ skipped & $\mathcal{O}(N^2)$ skipped \\
        \bottomrule
    \end{tabular}
    }
\end{table*}

\section{Limitations and Conclusion}
\label{sec:conclusion}

\subsection{Limitations}
\label{sec:limitations}

Three practical limitations define clear directions for future work. First, HSR relies on explicit entity-edge structure in the induced 2-complex $K = (V, E, \Sigma)$. On structured knowledge graphs and formal relational sequences, complex construction is exact; on raw prose, heuristic entity span extraction yields modest gains on CLUTRR (Table~\ref{tab:tier2_clutrr}), while partitioning documents into separate passage stalks forfeits cross-passage token self-attention on MuSiQue (Table~\ref{tab:tier4_musique}). Integrating differentiable complex induction directly over token-level cross-attention represents a promising next step. Second, restricting transport operators to $SO(d)$ enforces norm-preserving invertibility, which aligns closely with group symmetries and multi-relational composition; extending stalk geometry to contractive semigroups would broaden applicability to irreversible causal processes and asymmetric subsumption hierarchies. Third, while matrix-free Jacobi-PCG resolves Dirichlet equilibrium on $N=512$ entities in $19.03\,\text{ms}$ with $< 10^{-6}$ relative residual (Table~\ref{tab:scaling}), exact eigendecomposition of $\Delta_1$ scales cubically in edge count $M$ and unchorded chain graphs require $\mathcal{O}(\operatorname{diam}(K))$ CG steps, motivating Chebyshev heat-kernel filters or Lanczos subspace iteration for large complexes.

\subsection{Conclusion}
\label{sec:conclusion_summary}

We introduced the Harmonic Sheaf Reasoner (HSR), which formulates multi-hop relational inference as boundary-value Dirichlet equilibrium ($L_0 X^* = 0$) over surjective $SO(d)$ matrix-exponential restriction maps on an induced 2-cell cellular sheaf, paired with a gauge-invariant 2-complex cohomology gate ($\mathcal{O}_K$) for selective abstention. Across controlled non-abelian $\text{CRRC-}S_4$ composition, HSR achieves $1.0000$ accuracy up to $k=20$, $0.9826$ contradiction AUROC, and $1.0000$ belief revision, outperforming converged position-shifted CoT Transformers, $24$-iteration Looped Transformers, and Graph R-GCNs (Table~\ref{tab:tier1_crrc}). Across all $12$ standard GraIL inductive knowledge graph benchmarks, HSR achieves the highest macro-average $\text{MRR}$ ($0.4546$, Table~\ref{tab:tier3_kg}), improves CLUTRR OOD accuracy over $\text{RoBERTa-base}$ and $\text{R-GCN}$ (Table~\ref{tab:tier2_clutrr}), and scales to $512$ entities in $19.03\,\text{ms}$ via verified Jacobi-PCG solves (Table~\ref{tab:scaling}). Grounding relational inference in discrete exterior calculus and sheaf cohomology provides a principled foundation for reasoning systems that generalize systematically across depth and abstain when premises conflict.

\clearpage
\section*{Impact Statement}

This paper presents work whose goal is to advance the mathematical foundations and empirical reliability of machine learning systems for relational reasoning. By equipping neural architectures with a topological mechanism to detect contradictory premises and abstain rather than fabricate unsupported answers, this research has potential positive societal impacts in high-stakes decision-support domains such as knowledge-base verification, legal auditing, and regulatory compliance. Because the proposed solver operates downstream of learned feature extractors, deployment in safety-critical settings still requires careful validation of upstream entity and relation extraction pipelines to ensure that parsing noise does not trigger false abstentions or overlook subtle semantic ambiguities. We foresee no direct negative societal consequences beyond those common to general-purpose representation learning.

\section*{Use of AI Assistants}
We used an AI assistant (Gemini, Google) during this project. It assisted with writing and debugging parts of the benchmark and plotting code, drafting and revising text across all sections, and generating the architectural overview schematic (Figure~\ref{fig:overview}). The authors conceived and designed the study, formulated the theoretical framework, executed all experiments, and verified every reported number, figure, and table against the raw result files produced by the experiment code. The authors take full responsibility for the content of the paper.

\bibliography{example_paper}

@inproceedings{wei2022chain,
author = {Wei, Jason and Wang, Xuezhi and Schuurmans, Dale and Bosma, Maarten and Ichter, Brian and Xia, Fei and Chi, Ed H. and Le, Quoc V. and Zhou, Denny},
title = {Chain-of-thought prompting elicits reasoning in large language models},
year = {2022},
isbn = {9781713871088},
publisher = {Curran Associates Inc.},
address = {Red Hook, NY, USA},
booktitle = {Proceedings of the 36th International Conference on Neural Information Processing Systems},
articleno = {1800},
numpages = {14},
location = {New Orleans, LA, USA},
series = {NIPS '22}
}

@inproceedings{dziri2023faith,
author = {Dziri, Nouha and Lu, Ximing and Sclar, Melanie and Li, Xiang Lorraine and Jiang, Liwei and Lin, Bill Yuchen and West, Peter and Bhagavatula, Chandra and Le Bras, Ronan and Hwang, Jena D. and Sanyal, Soumya and Welleck, Sean and Ren, Xiang and Ettinger, Allyson and Harchaoui, Zaid and Choi, Yejin},
title = {Faith and fate: limits of transformers on compositionality},
year = {2023},
publisher = {Curran Associates Inc.},
address = {Red Hook, NY, USA},
booktitle = {Proceedings of the 37th International Conference on Neural Information Processing Systems},
articleno = {3081},
numpages = {40},
location = {New Orleans, LA, USA},
series = {NIPS '23}
}

@article{hansen2019toward,
   title={Toward a spectral theory of cellular sheaves},
   volume={3},
   ISSN={2367-1734},
   url={http://dx.doi.org/10.1007/s41468-019-00038-7},
   DOI={10.1007/s41468-019-00038-7},
   number={4},
   journal={Journal of Applied and Computational Topology},
   publisher={Springer Science and Business Media LLC},
   author={Hansen, Jakob and Ghrist, Robert},
   year={2019},
   month=Aug, pages={315–358} }

@inproceedings{bodnar2022neural,
author = {Bodnar, Cristian and Di Giovanni, Francesco and Chamberlain, Benjamin P. and Li{\`o}, Pietro and Bronstein, Michael},
title = {Neural sheaf diffusion: a topological perspective on heterophily and oversmoothing in GNNs},
year = {2022},
isbn = {9781713871088},
publisher = {Curran Associates Inc.},
address = {Red Hook, NY, USA},
booktitle = {Proceedings of the 36th International Conference on Neural Information Processing Systems},
articleno = {1346},
numpages = {15},
location = {New Orleans, LA, USA},
series = {NIPS '22}
}

@misc{barbero2022sheaf,
      title={Sheaf Neural Networks with Connection Laplacians}, 
      author={Federico Barbero and Cristian Bodnar and Haitz Sáez de Ocáriz Borde and Michael Bronstein and Petar Veličković and Pietro Liò},
      year={2022},
      eprint={2206.08702},
      archivePrefix={arXiv},
      primaryClass={cs.LG},
      url={https://arxiv.org/abs/2206.08702}, 
}

@InProceedings{seely2026sheaf,
  title = 	 {Sheaf Cohomology of Linear Predictive Coding Networks},
  author =       {Seely, Jeffrey},
  booktitle = 	 {Proceedings of the 4th (2025) and 3rd (2024) NeurIPS Workshops on Symmetry and Geometry in Neural Representations},
  pages = 	 {478--491},
  year = 	 {2026},
  editor = 	 {Acosta, Francisco and Azeglio, Simone and Tolooshams, Bahareh and van de Geijn, Chase and Shewmake, Christian and Sanborn, Sophia and Miolane, Nina},
  volume = 	 {282},
  series = 	 {Proceedings of Machine Learning Research},
  month = 	 {14 Dec 2024--07 Dec 2025},
  publisher =    {PMLR},
  url = 	 {https://proceedings.mlr.press/v282/seely26a.html}
}

@misc{bosca2026neural,
      title={Neural Networks as Local-to-Global Computations}, 
      author={Vicente Bosca and Robert Ghrist},
      year={2026},
      eprint={2603.14831},
      archivePrefix={arXiv},
      primaryClass={math.AT},
      url={https://arxiv.org/abs/2603.14831}, 
}

@inproceedings{sinha2019clutrr,
    title = "{CLUTRR}: A Diagnostic Benchmark for Inductive Reasoning from Text",
    author = "Sinha, Koustuv  and
      Sodhani, Shagun  and
      Dong, Jin  and
      Pineau, Joelle  and
      Hamilton, William L.",
    editor = "Inui, Kentaro  and
      Jiang, Jing  and
      Ng, Vincent  and
      Wan, Xiaojun",
    booktitle = "Proceedings of the 2019 Conference on Empirical Methods in Natural Language Processing and the 9th International Joint Conference on Natural Language Processing ({EMNLP}-{IJCNLP})",
    month = nov,
    year = "2019",
    address = "Hong Kong, China",
    publisher = "Association for Computational Linguistics",
    url = "https://aclanthology.org/D19-1458/",
    doi = "10.18653/v1/D19-1458",
    pages = "4506--4515"
}

@inproceedings{teru2020inductive,
author = {Teru, Komal K. and Denis, Etienne G. and Hamilton, William L.},
title = {Inductive relation prediction by subgraph reasoning},
year = {2020},
publisher = {JMLR.org},
booktitle = {Proceedings of the 37th International Conference on Machine Learning},
articleno = {876},
numpages = {10},
series = {ICML'20}
}

@article{trivedi2022musique,
    title = "{M}u{S}i{Q}ue: Multihop Questions via Single-hop Question Composition",
    author = "Trivedi, Harsh  and
      Balasubramanian, Niranjan  and
      Khot, Tushar  and
      Sabharwal, Ashish",
    editor = "Roark, Brian  and
      Nenkova, Ani",
    journal = "Transactions of the Association for Computational Linguistics",
    volume = "10",
    year = "2022",
    address = "Cambridge, MA",
    publisher = "MIT Press",
    url = "https://aclanthology.org/2022.tacl-1.31/",
    doi = "10.1162/tacl_a_00475",
    pages = "539--554"
}

@article{eckmann1944harmonische,
  title={Harmonische Funktionen und Randwertaufgaben in einem Komplex},
  author={Beno Eckmann},
  journal={Commentarii Mathematici Helvetici},
  year={1944},
  volume={17},
  pages={240-255},
  url={https://api.semanticscholar.org/CorpusID:119969053}
}

@inproceedings{duta2023sheaf,
author = {Duta, Iulia and Cassar{\`a}, Giulia and Silvestri, Fabrizio and Li{\`o}, Pietro},
title = {Sheaf hypergraph networks},
year = {2023},
publisher = {Curran Associates Inc.},
address = {Red Hook, NY, USA},
booktitle = {Proceedings of the 37th International Conference on Neural Information Processing Systems},
articleno = {529},
numpages = {13},
location = {New Orleans, LA, USA},
series = {NIPS '23}
}

@misc{borgi2025polynomial,
      title={Polynomial Neural Sheaf Diffusion: A Spectral Filtering Approach on Cellular Sheaves}, 
      author={Alessio Borgi and Fabrizio Silvestri and Pietro Liò},
      year={2026},
      eprint={2512.00242},
      archivePrefix={arXiv},
      primaryClass={cs.LG},
      url={https://arxiv.org/abs/2512.00242}, 
}

@inproceedings{andre2026cooperative,
title={Cooperative Sheaf Neural Networks},
author={Andr{\'e} Ribeiro and Ana Luiza Tenorio and Juan Belieni and Amauri H Souza and Diego Mesquita},
booktitle={The Fourteenth International Conference on Learning Representations},
year={2026},
url={https://openreview.net/forum?id=AHpexliCTM}
}

@misc{yokoyama2026relative,
      title={Relative Obstructions and Spectral Diagnostics for Sheaves on Cell Complexes}, 
      author={Shinobu Yokoyama},
      year={2026},
      eprint={2601.19056},
      archivePrefix={arXiv},
      primaryClass={math.AT},
      url={https://arxiv.org/abs/2601.19056}, 
}

@article{ghrist2022cellular,
   title={Cellular sheaves of lattices and the Tarski Laplacian},
   volume={24},
   ISSN={1532-0081},
   url={http://dx.doi.org/10.4310/HHA.2022.v24.n1.a16},
   DOI={10.4310/hha.2022.v24.n1.a16},
   number={1},
   journal={Homology, Homotopy and Applications},
   publisher={International Press of Boston},
   author={Ghrist, Robert and Riess, Hans},
   year={2022},
   pages={325–345} 
}

@misc{lake2018generalization,
      title={Generalization without systematicity: On the compositional skills of sequence-to-sequence recurrent networks}, 
      author={Brenden M. Lake and Marco Baroni},
      year={2018},
      eprint={1711.00350},
      archivePrefix={arXiv},
      primaryClass={cs.CL},
      url={https://arxiv.org/abs/1711.00350}, 
}

@inproceedings{anil2022exploring,
author = {Anil, Cem and Wu, Yuhuai and Andreassen, Anders and Lewkowycz, Aitor and Misra, Vedant and Ramasesh, Vinay and Slone, Ambrose and Gur-Ari, Guy and Dyer, Ethan and Neyshabur, Behnam},
title = {Exploring length generalization in large language models},
year = {2022},
isbn = {9781713871088},
publisher = {Curran Associates Inc.},
address = {Red Hook, NY, USA},
booktitle = {Proceedings of the 36th International Conference on Neural Information Processing Systems},
articleno = {2793},
numpages = {11},
location = {New Orleans, LA, USA},
series = {NIPS '22}
}

@article{hestenes1952methods,
  title   = {Methods of conjugate gradients for solving linear systems},
  author  = {Hestenes, Magnus R. and Stiefel, Eduard},
  journal = {Journal of Research of the National Bureau of Standards},
  volume  = {49},
  number  = {6},
  pages   = {409--436},
  year    = {1952},
  doi     = {10.6028/JRES.049.044}
}

@article{schulz1933iterative,
  author  = {Schulz, G{\"u}nther},
  title   = {Iterative Berechnung der reziproken Matrix},
  journal = {ZAMM - Journal of Applied Mathematics and Mechanics / Zeitschrift f{\"u}r Angewandte Mathematik und Mechanik},
  volume  = {13},
  number  = {1},
  pages   = {57--59},
  year    = {1933},
  doi     = {10.1002/zamm.19330130111}
}

@article{higham1986computing,
author = {Higham, Nicholas J.},
title = {Computing the Polar Decomposition—with Applications},
journal = {SIAM Journal on Scientific and Statistical Computing},
volume = {7},
number = {4},
pages = {1160-1174},
year = {1986},
doi = {10.1137/0907079},

URL = { 
    
        https://doi.org/10.1137/0907079
    
    

},
eprint = { 
    
        https://doi.org/10.1137/0907079
    
    

}
}

@article{su2024roformer,
author = {Su, Jianlin and Ahmed, Murtadha and Lu, Yu and Pan, Shengfeng and Bo, Wen and Liu, Yunfeng},
title = {RoFormer: Enhanced transformer with Rotary Position Embedding},
year = {2024},
issue_date = {Feb 2024},
publisher = {Elsevier Science Publishers B. V.},
address = {NLD},
volume = {568},
number = {C},
issn = {0925-2312},
url = {https://doi.org/10.1016/j.neucom.2023.127063},
doi = {10.1016/j.neucom.2023.127063},
journal = {Neurocomput.},
month = feb,
numpages = {12}
}

@misc{liu2019roberta,
title={Ro{\{}BERT{\}}a: A Robustly Optimized {\{}BERT{\}} Pretraining Approach},
author={Yinhan Liu and Myle Ott and Naman Goyal and Jingfei Du and Mandar Joshi and Danqi Chen and Omer Levy and Mike Lewis and Luke Zettlemoyer and Veselin Stoyanov},
year={2020},
url={https://openreview.net/forum?id=SyxS0T4tvS}
}

@inproceedings{dettmers2018convolutional,
author = {Dettmers, Tim and Minervini, Pasquale and Stenetorp, Pontus and Riedel, Sebastian},
title = {Convolutional 2D knowledge graph embeddings},
year = {2018},
isbn = {978-1-57735-800-8},
publisher = {AAAI Press},
booktitle = {Proceedings of the Thirty-Second AAAI Conference on Artificial Intelligence and Thirtieth Innovative Applications of Artificial Intelligence Conference and Eighth AAAI Symposium on Educational Advances in Artificial Intelligence},
articleno = {221},
numpages = {8},
location = {New Orleans, Louisiana, USA},
series = {AAAI'18/IAAI'18/EAAI'18}
}

@inproceedings{toutanova2015representing,
    title = "Representing Text for Joint Embedding of Text and Knowledge Bases",
    author = "Toutanova, Kristina  and
      Chen, Danqi  and
      Pantel, Patrick  and
      Poon, Hoifung  and
      Choudhury, Pallavi  and
      Gamon, Michael",
    editor = "M{\`a}rquez, Llu{\'i}s  and
      Callison-Burch, Chris  and
      Su, Jian",
    booktitle = "Proceedings of the 2015 Conference on Empirical Methods in Natural Language Processing",
    month = sep,
    year = "2015",
    address = "Lisbon, Portugal",
    publisher = "Association for Computational Linguistics",
    url = "https://aclanthology.org/D15-1174/",
    doi = "10.18653/v1/D15-1174",
    pages = "1499--1509"
}

@inproceedings{guo2017calibration,
author = {Guo, Chuan and Pleiss, Geoff and Sun, Yu and Weinberger, Kilian Q.},
title = {On calibration of modern neural networks},
year = {2017},
publisher = {JMLR.org},
booktitle = {Proceedings of the 34th International Conference on Machine Learning - Volume 70},
pages = {1321–1330},
numpages = {10},
location = {Sydney, NSW, Australia},
series = {ICML'17}
}

@article{singer2011angular,
title = {Angular synchronization by eigenvectors and semidefinite programming},
journal = {Applied and Computational Harmonic Analysis},
volume = {30},
number = {1},
pages = {20-36},
year = {2011},
issn = {1063-5203},
doi = {https://doi.org/10.1016/j.acha.2010.02.001},
url = {https://www.sciencedirect.com/science/article/pii/S1063520310000205},
author = {A. Singer}
}

@article{boumal2014cramer,
   title={Cramer-Rao bounds for synchronization of rotations},
   volume={3},
   ISSN={2049-8772},
   url={http://dx.doi.org/10.1093/imaiai/iat006},
   DOI={10.1093/imaiai/iat006},
   number={1},
   journal={Information and Inference},
   publisher={Oxford University Press (OUP)},
   author={Boumal, N. and Singer, A. and Absil, P.- A. and Blondel, V. D.},
   year={2013},
   month=Sept, pages={1–39} 
}

@inproceedings{huang2013consistent,
author = {Huang, Qi-Xing and Guibas, Leonidas},
title = {Consistent shape maps via semidefinite programming},
year = {2013},
publisher = {Eurographics Association},
address = {Goslar, DEU},
booktitle = {Proceedings of the Eleventh Eurographics/ACMSIGGRAPH Symposium on Geometry Processing},
pages = {177–186},
numpages = {10},
location = {Genova, Italy},
series = {SGP '13}
}

@misc{zhou2016multi,
      title={Multi-Image Matching via Fast Alternating Minimization}, 
      author={Xiaowei Zhou and Menglong Zhu and Kostas Daniilidis},
      year={2015},
      eprint={1505.04845},
      archivePrefix={arXiv},
      primaryClass={cs.CV},
      url={https://arxiv.org/abs/1505.04845}, 
}

@inproceedings{sun2019rotate,
title={RotatE: Knowledge Graph Embedding by Relational Rotation in Complex Space},
author={Zhiqing Sun and Zhi-Hong Deng and Jian-Yun Nie and Jian Tang},
booktitle={International Conference on Learning Representations},
year={2019},
url={https://openreview.net/forum?id=HkgEQnRqYQ},
}

@inproceedings{schlichtkrull2018modeling,
author = {Schlichtkrull, Michael and Kipf, Thomas N. and Bloem, Peter and van den Berg, Rianne and Titov, Ivan and Welling, Max},
title = {Modeling Relational Data with Graph Convolutional Networks},
year = {2018},
isbn = {978-3-319-93416-7},
publisher = {Springer-Verlag},
address = {Berlin, Heidelberg},
url = {https://doi.org/10.1007/978-3-319-93417-4_38},
doi = {10.1007/978-3-319-93417-4_38},
booktitle = {The Semantic Web: 15th International Conference, ESWC 2018, Heraklion, Crete, Greece, June 3–7, 2018, Proceedings},
pages = {593–607},
numpages = {15}
}

@book{hall2015lie,
  author    = {Hall, Brian C.},
  title     = {Lie Groups, Lie Algebras, and Representations: An Elementary Introduction},
  edition   = {2},
  series    = {Graduate Texts in Mathematics},
  volume    = {222},
  publisher = {Springer},
  address   = {Cham},
  year      = {2015},
  pages     = {xiii+449},
  isbn      = {978-3-319-13466-6},
  issn      = {0072-5285},
  doi       = {10.1007/978-3-319-13467-3},
  url       = {https://doi.org/10.1007/978-3-319-13467-3}
}

@inproceedings{traub2024overcoming,
author = {Traub, Jeremias and Bungert, Till J. and L{\"u}th, Carsten T. and Baumgartner, Michael and Maier-Hein, Klaus H. and Maier-Hein, Lena and J{\"a}ger, Paul F.},
title = {Overcoming common flaws in the evaluation of selective classification systems},
year = {2024},
isbn = {9798331314385},
publisher = {Curran Associates Inc.},
address = {Red Hook, NY, USA},
booktitle = {Proceedings of the 38th International Conference on Neural Information Processing Systems},
articleno = {76},
numpages = {25},
location = {Vancouver, BC, Canada},
series = {NIPS '24}
}

@inproceedings{giannou2023looped,
author = {Giannou, Angeliki and Rajput, Shashank and Sohn, Jy-yong and Lee, Kangwook and Lee, Jason D. and Papailiopoulos, Dimitris},
title = {Looped transformers as programmable computers},
year = {2023},
publisher = {JMLR.org},
booktitle = {Proceedings of the 40th International Conference on Machine Learning},
articleno = {458},
numpages = {45},
location = {Honolulu, Hawaii, USA},
series = {ICML'23}
}

@misc{gebhart2023knowledge,
      title={Knowledge Sheaves: A Sheaf-Theoretic Framework for Knowledge Graph Embedding}, 
      author={Thomas Gebhart and Jakob Hansen and Paul Schrater},
      year={2023},
      eprint={2110.03789},
      archivePrefix={arXiv},
      primaryClass={cs.LG},
      url={https://arxiv.org/abs/2110.03789}, 
}

@inbook{bai2019deep,
title = {Deep equilibrium models},
year = {2019},
publisher = {Curran Associates Inc.},
address = {Red Hook, NY, USA},
booktitle = {Proceedings of the 33rd International Conference on Neural Information Processing Systems},
articleno = {63},
numpages = {12}
}

@inproceedings{gu2020implicit,
author = {Gu, Fangda and Chang, Heng and Zhu, Wenwu and Sojoudi, Somayeh and El Ghaoui, Laurent},
title = {Implicit graph neural networks},
year = {2020},
isbn = {9781713829546},
publisher = {Curran Associates Inc.},
address = {Red Hook, NY, USA},
booktitle = {Proceedings of the 34th International Conference on Neural Information Processing Systems},
articleno = {1005},
numpages = {12},
location = {Vancouver, BC, Canada},
series = {NIPS '20}
}
\bibliographystyle{icml2026}

\newpage
\appendix
\onecolumn
\appendix

\section{Theoretical Proofs}
\label{app:proofs}

\subsection{Proof of Proposition~\ref{prop:path_invariance}}

\begin{proof}
Extend the orientation assignment of $K = (V, E, \Sigma)$ so that traversing an edge $e = (u, v) \in E$ in the reverse direction $e^{-1} = (v, u)$ applies the inverse restriction map $R_{e^{-1}} = R_e^\top \in SO(d)$. Assigning the path-ordered product $\operatorname{Hol}(\gamma) = \prod_{e \in \gamma} R_e$ to each closed walk $\gamma$ based at $q_u$ defines a group homomorphism $\operatorname{Hol}: \pi_1(K^{(1)}, q_u) \to SO(d)$ from the fundamental group of the 1-skeleton $K^{(1)} = (V, E)$.

Attaching the 2-cells $\Sigma$ to form the 2-skeleton $K^{(2)} = K$ presents the fundamental group $\pi_1(K^{(2)}, q_u)$ as the quotient of $\pi_1(K^{(1)}, q_u)$ by the normal subgroup $\langle\langle \partial \Sigma \rangle\rangle$ generated by conjugates of boundary loops of 2-cells $\sigma \in \Sigma$. For every triangular 2-cell $\sigma = (a, b, c) \in \Sigma$, the cocycle condition $R_{e_{bc}} R_{e_{ab}} = R_{e_{ac}}$ implies that the boundary holonomy around $\partial \sigma$ equals the identity:
\begin{equation}
    R_{e_{ac}}^\top R_{e_{bc}} R_{e_{ab}} = I_d.
\end{equation}
Because every conjugate $w (\partial \sigma) w^{-1}$ maps to $\operatorname{Hol}(w) I_d \operatorname{Hol}(w)^{-1} = I_d$, we have $\langle\langle \partial \Sigma \rangle\rangle \subseteq \ker(\operatorname{Hol})$, so $\operatorname{Hol}$ descends well-definedly to a group homomorphism $\overline{\operatorname{Hol}}: \pi_1(K^{(2)}, q_u) \to SO(d)$.

Now consider any two directed walks $\gamma_1, \gamma_2$ in $K^{(1)}$ from $q_u$ to a vertex $v \in V$. Their concatenation $\gamma_2^{-1} \cdot \gamma_1$ is a closed walk based at $q_u$ representing an element $[\gamma_2^{-1} \cdot \gamma_1] \in \pi_1(K^{(2)}, q_u)$. By the hypothesis $\overline{\operatorname{Hol}}(\pi_1(K^{(2)}, q_u)) = \{I_d\}$, we obtain
\begin{equation}
    \left(\prod_{e \in \gamma_2(q_u \to v)} R_e\right)^\top \left(\prod_{e \in \gamma_1(q_u \to v)} R_e\right) = \overline{\operatorname{Hol}}([\gamma_2^{-1} \cdot \gamma_1]) = I_d,
\end{equation}
and therefore $\prod_{e \in \gamma_1(q_u \to v)} R_e = \prod_{e \in \gamma_2(q_u \to v)} R_e$. Consequently, the frame assignment
\begin{equation}
    X^*_v = \prod_{e \in \gamma(q_u \to v)} R_e \in SO(d)
\end{equation}
is well-defined for every $v \in V$ independent of path choice and path length $|\gamma|$, with $X^*_{q_u} = I_d$ for the empty path at $q_u$.

For any directed edge $e = (u, v) \in E$, appending $e$ to a path from $q_u$ to $u$ yields a valid path from $q_u$ to $v$, giving $X^*_v = R_e X^*_u$. Substituting this relation into the Dirichlet objective~\eqref{eq:dirichlet_opt} with unit weights $w_e = 1$ gives
\begin{equation}
    \mathcal{E}(X^*) = \frac{1}{2} \sum_{e=(u,v) \in E} \|X^*_v - R_e X^*_u\|_F^2 = 0.
\end{equation}
Since $\mathcal{E}(X) \ge 0$ for all $X$, $X^*$ is a global minimizer. To verify uniqueness, let $\tilde{X}$ be any assignment satisfying $\tilde{X}_{q_u} = I_d$ and $\mathcal{E}(\tilde{X}) = 0$. Then $\tilde{X}_v = R_e \tilde{X}_u$ across every edge $e = (u, v) \in E$. Because $K^{(1)}$ is connected, induction on path distance from $q_u$ implies $\tilde{X}_v = X^*_v$ for all $v \in V$.

Finally, because $X^*_v \in SO(d) \subset O(d)$, all singular values of $X^*_v$ equal $1$, so $\|X^*_v\|_2 = 1$ and $(X^*_v)^\top X^*_v = I_d$. In the limit $\epsilon \to 0$, the Newton-Schulz polar retraction~\eqref{eq:newton_schulz} satisfies
\begin{equation}
    Y^{(1)}_v = \frac{1}{2} X^*_v \left(3 I_d - (X^*_v)^\top X^*_v\right) = \frac{1}{2} X^*_v (2 I_d) = X^*_v,
\end{equation}
so $\hat{X}_v = X^*_v$ is a fixed point of the retraction. Evaluating the holonomy discrepancy 1-cochain~\eqref{eq:holonomy_cochain} gives $\Omega_e = (X^*_v)^\top R_e X^*_u - I_d = (X^*_v)^\top X^*_v - I_d = 0$ for every $e \in E$ and $\mathcal{K}_\Sigma = 0$, hence $\mathcal{O}_K = 0$.
\end{proof}

\subsection{Proof of Proposition~\ref{prop:obstruction}}

\begin{proof}
Because $K = (V, E, \Sigma)$ is connected, the Dirichlet equilibrium solution $X^*_v$ is strictly non-zero on every vertex $v \in V$, so polar retraction~\eqref{eq:newton_schulz} produces orthogonal frames $\hat{X}_v \in O(d)$ for all $v \in V$. Let $C = (e_1, \dots, e_k)$ be a simple oriented cycle visiting vertices $v_0, v_1, \dots, v_k = v_0$, where step $j$ traverses from $v_{j-1}$ to $v_j$. If an edge $e = (v_j, v_{j-1}) \in E$ is stored with reference orientation opposite to the traversal of $C$, replacing $R_e$ with $R_{e^{-1}} = R_e^\top$ replaces $\Omega_e = \hat{X}_{v_{j-1}}^\top R_e \hat{X}_{v_j} - I_d$ with $\Omega_{e^{-1}} = \hat{X}_{v_j}^\top R_e^\top \hat{X}_{v_{j-1}} - I_d = \Omega_e^\top$, preserving its Frobenius norm identically ($\|\Omega_e^\top\|_F = \|\Omega_e\|_F$). We therefore denote the traversal-aligned restriction maps and discrepancy blocks along $C$ by $R_{e_j}$ and $\Omega_{e_j}$.

\paragraph{Part 1 (Unconditional Global Holonomy Discrepancy Bound).}
For any orthogonal vertex frame assignment $\hat{X} \in O(d)^{|V|}$, orthogonality $\hat{X}_{v_j} \hat{X}_{v_j}^\top = I_d$ allows us to rewrite Equation~\eqref{eq:holonomy_cochain} (with $w_e = 1$) as
\begin{equation}
    R_{e_j} \hat{X}_{v_{j-1}} = \hat{X}_{v_j} \left(I_d + \Omega_{e_j}\right), \qquad j = 1, \dots, k.
\end{equation}
Applying this identity inductively around the cycle $C$ from $v_0$ back to $v_k = v_0$ yields
\begin{equation}
    H_C \hat{X}_{v_0} = R_{e_k} \cdots R_{e_1} \hat{X}_{v_0} = \hat{X}_{v_0} (I_d + \Omega_{e_k}) \cdots (I_d + \Omega_{e_1}).
    \label{eq:cycle_telescope}
\end{equation}
Because $\hat{X}_{v_0} \in O(d)$ is norm-preserving under right multiplication, subtracting $\hat{X}_{v_0}$ from both sides of~\eqref{eq:cycle_telescope} gives
\begin{equation}
    \|H_C - I_d\|_F = \|H_C \hat{X}_{v_0} - \hat{X}_{v_0}\|_F = \left\| \prod_{j=1}^k (I_d + \Omega_{e_j}) - I_d \right\|_F.
    \label{eq:holonomy_expand}
\end{equation}
Observe that each factor $U_j := I_d + \Omega_{e_j} = \hat{X}_{v_j}^\top R_{e_j} \hat{X}_{v_{j-1}}$ is a product of orthogonal matrices and therefore satisfies $U_j \in O(d)$. Expanding the product via the telescoping identity
\begin{equation}
    \prod_{j=1}^k U_j - I_d = \sum_{j=1}^k \left(\prod_{m=j+1}^k U_m\right) \Omega_{e_j}
\end{equation}
and applying the triangle inequality together with orthogonal invariance of the Frobenius norm ($\|U_m Z\|_F = \|Z\|_F$) yields
\begin{equation}
    \|H_C - I_d\|_F \le \sum_{j=1}^k \left\| \left(\prod_{m=j+1}^k U_m\right) \Omega_{e_j} \right\|_F = \sum_{j=1}^k \|\Omega_{e_j}\|_F.
\end{equation}
By the Cauchy-Schwarz inequality across the $k$ edges of $C$,
\begin{equation}
    \|H_C - I_d\|_F \le \sqrt{k} \left(\sum_{j=1}^k \|\Omega_{e_j}\|_F^2\right)^{1/2} \le \sqrt{k} \|\Omega\|_F,
\end{equation}
which establishes $\|\Omega\|_F \ge \frac{1}{\sqrt{k}} \|H_C - I_d\|_F > 0$ globally without any small-norm restriction.

\paragraph{Part 2 (Filled 2-Cell Curvature Bound).}
If $C$ bounds a triangulated 2-chain in $\Sigma$, then $\mathbf{1}_C \in \operatorname{im}(B_1^\top)$ is orthogonal to $\ker(\Delta_1)$. However, because $H_C \neq I_d$, Proposition~\ref{prop:path_invariance} implies that not all triangles $\sigma \in \Sigma$ can satisfy the cocycle condition $R_{ac}^\top R_{bc} R_{ab} = I_d$; at least one triangle $\sigma = (a, b, c) \in \Sigma$ must carry $H_\sigma = R_{ac}^\top R_{bc} R_{ab} \neq I_d$. Retaining this term in $\mathcal{K}_\Sigma = \frac{1}{|\Sigma|} \sum_{\tau \in \Sigma} \|H_\tau - I_d\|_F^2$ in Equation~\eqref{eq:obstruction_score} yields
\begin{equation}
    \mathcal{O}_K \ge \sqrt{\mathcal{K}_\Sigma} \ge \frac{1}{\sqrt{|\Sigma|}} \|H_\sigma - I_d\|_F > 0
\end{equation}
unconditionally for arbitrary discrete group discrepancies.

\paragraph{Part 3 (Unfilled Harmonic Cycle Bound).}
Let $\mathbf{1}_C \in \mathbb{R}^M$ denote the signed indicator 1-chain supported on $C$ with $\|\mathbf{1}_C\|_2 = \sqrt{k}$. Since $C$ is a closed cycle, $B_0^\top \mathbf{1}_C = 0$, so $\mathbf{1}_C \perp \operatorname{im}(B_0)$. Because $B_1 \mathbf{1}_C = 0$, we also have $\mathbf{1}_C \perp \operatorname{im}(B_1^\top)$, hence $\mathbf{1}_C \in \ker(\Delta_1)$ by the discrete Hodge decomposition $\mathbb{R}^M = \operatorname{im}(B_0) \oplus \operatorname{im}(B_1^\top) \oplus \ker(\Delta_1)$. Decomposing $\Omega = \Omega_{\text{exact}} + \Omega_{\text{coexact}} + \Omega_{\text{harm}}$ with $\Omega_{\text{harm}} = \Pi_{\ker(\Delta_1)} \Omega$, orthogonality gives
\begin{equation}
    \sum_{j=1}^k \Omega_{e_j} = \sum_{e \in E} (\mathbf{1}_C)_e \Omega_e = \sum_{e \in E} (\mathbf{1}_C)_e (\Omega_{\text{harm}})_e.
\end{equation}
Applying the Cauchy-Schwarz inequality coordinate-wise and summing over $(a, b) \in \{1, \dots, d\}^2$ gives
\begin{equation}
    \left\|\sum_{j=1}^k \Omega_{e_j}\right\|_F \le \|\mathbf{1}_C\|_2 \|\Omega_{\text{harm}}\|_F = \sqrt{k} \left\|\Pi_{\ker(\Delta_1)} \Omega\right\|_F.
    \label{eq:harm_cs}
\end{equation}
Expanding the product in~\eqref{eq:holonomy_expand} into linear and higher-order multilinear terms gives
\begin{equation}
    \prod_{j=1}^k (I_d + \Omega_{e_j}) - I_d = \sum_{j=1}^k \Omega_{e_j} + \sum_{r=2}^k \sum_{1 \le j_1 < \dots < j_r \le k} \Omega_{e_{j_r}} \cdots \Omega_{e_{j_1}}.
\end{equation}
Let $s_j = \|\Omega_{e_j}\|_F$. By submultiplicativity of the Frobenius norm and the elementary symmetric polynomial bound $\sum_{j_1 < \dots < j_r} s_{j_r} \cdots s_{j_1} \le \frac{1}{r!}\left(\sum_{j=1}^k s_j\right)^r \le \frac{1}{r!}\left(\sqrt{k}\|\Omega\|_F\right)^r$, whenever $\sqrt{k}\|\Omega\|_F < \frac{1}{2}$ the remainder norm satisfies
\begin{equation}
    \left\| \prod_{j=1}^k (I_d + \Omega_{e_j}) - I_d - \sum_{j=1}^k \Omega_{e_j} \right\|_F
    \le \sum_{r=2}^k \frac{(\sqrt{k}\|\Omega\|_F)^r}{r!}
    \le k \|\Omega\|_F^2 \sum_{r=2}^\infty \frac{(1/2)^{r-2}}{r!}
    < 2k \|\Omega\|_F^2.
\end{equation}
Combining this remainder bound with~\eqref{eq:holonomy_expand} and~\eqref{eq:harm_cs} yields
\begin{equation}
    \sqrt{k} \left\|\Pi_{\ker(\Delta_1)} \Omega\right\|_F \ge \left\|\sum_{j=1}^k \Omega_{e_j}\right\|_F \ge \|H_C - I_d\|_F - 2k \|\Omega\|_F^2,
\end{equation}
and multiplying by $\sqrt{|E| / (kd)}$ in Equation~\eqref{eq:obstruction_score} gives $\mathcal{O}_K \ge \sqrt{\frac{|E|}{kd}}\left(\|H_C - I_d\|_F - 2k \|\Omega\|_F^2\right) > 0$.
\end{proof}

\section{Experimental Details and Hyperparameters}
\label{app:hyperparams}

\subsection{Compute Infrastructure and Statistical Protocol}

All experiments were executed on a dual NVIDIA RTX 6000 Ada Generation workstation ($49\,\text{GB}$ VRAM per GPU) using PyTorch with TF32 matrix multiplication enabled. Every model and baseline across Tiers 1 through 4 was evaluated across three fixed random seeds ($42, 1024, 2025$), reporting sample mean and standard deviation ($\text{mean} \pm \text{std}$). All linear solves in the Dirichlet equilibrium solver and 1-Hodge eigendecomposition were executed in full $\text{FP32}$ precision with Tikhonov damping $\epsilon = 10^{-6}$ to ensure numerical stability.

\subsection{Tier-by-Tier Hyperparameters}

Table~\ref{tab:hyperparams} summarizes the architectural dimensions, optimizer settings, and loss weights used for HSR across each benchmark tier.

\begin{table*}[t]
    \centering
    \caption{Hyperparameter and training configuration summary for the Harmonic Sheaf Reasoner (HSR) across all four benchmark tiers.}
    \label{tab:hyperparams}
    \resizebox{\textwidth}{!}{
    \begin{tabular}{lcccc}
        \toprule
        \textbf{Hyperparameter} & \textbf{Tier 1 ($\text{CRRC-}S_4$)} & \textbf{Tier 2 (CLUTRR)} & \textbf{Tier 3 (Inductive KG)} & \textbf{Tier 4 (MuSiQue)} \\
        \midrule
        Text / Token Backbone & Learned Embedding ($d_{\text{emb}}=128$) & $\text{RoBERTa-base}$ ($125\text{M}$) & Learned Relation Skew & $\text{RoBERTa-base}$ ($125\text{M}$) \\
        Stalk Dimension ($d$) & $24$ & $24$ & $24$ & $16$ \\
        Newton-Schulz Steps ($S$) & $5$ & $5$ & $5$ & $5$ \\
        Optimizer & AdamW & AdamW & AdamW & AdamW \\
        Learning Rate & $1.5 \times 10^{-3}$ & $3.0 \times 10^{-5}$ & $3.0 \times 10^{-3}$ & $2.0 \times 10^{-5}$ \\
        Weight Decay & $1.0 \times 10^{-4}$ & $1.0 \times 10^{-2}$ & $1.0 \times 10^{-4}$ & $1.0 \times 10^{-2}$ \\
        LR Schedule & Constant & Linear ($10\%$ warmup) & Constant & Linear ($10\%$ warmup) \\
        Batch Size & $64$ & $24$ & $32$ & $12$ \\
        Training Duration & $3{,}500$ steps & $4$ epochs & $650$ steps & $4$ epochs \\
        Gradient Clip Norm & $1.0$ & $1.0$ & None & $1.0$ \\
        Dirichlet Weight ($\lambda_{\text{dir}}$) & $0.50$ & $0.25$ & $0.00$ & $0.00$ \\
        Cocycle Weight ($\lambda_{\text{coc}}$) & $3.00$ & $1.50$ & $0.10$ & $0.25$ \\
        Orthogonality Weight ($\lambda_{\text{orth}}$) & $2.00$ & $0.00$ & $0.00$ & $0.00$ \\
        Obstruction Weight / Margin ($\lambda_{\text{obs}}, m$) & $1.00,\; m=1.0$ & $1.00,\; m=0.9$ & $0.00,\; \text{N/A}$ & $0.25,\; m=0.8$ \\
        \bottomrule
    \end{tabular}
    }
\end{table*}

\paragraph{Tier 1 ($\text{CRRC-}S_4$) Curriculum and Baselines.}
Training episodes sample cycle lengths $k \in \{3, 3, 4, 5\}$ for the first $900$ steps and $k \in \{3, 4, 5, 6\}$ thereafter, with $20\%$ of training batches drawn from the mid-stream retraction split ($\tau_{\text{rec}} = 60.0$) and $c \in \{0, 1, 2, 3\}$ consistent triangular chords. The abstention gate ramps linearly from $0$ to $1$ between steps $700$ and $1{,}400$. RoPE-Matched ($d_{\text{model}}=64$, $4$ layers, $4$ heads, $\text{lr}=10^{-3}$), RoPE-Large ($d_{\text{model}}=256$, $6$ layers, $8$ heads, $\text{lr}=6 \times 10^{-4}$), RoPE-CoT-Supervised, and RoPE-PosShift-CoT train for $10{,}000$ steps with $300$-step linear warmup and cosine decay on canonical clause orderings; Looped-RoPE ($d_{\text{model}}=256$, $8$ heads, $24$ shared-block iterations, $\text{lr}=6 \times 10^{-4}$) trains for $8{,}000$ steps with positional-offset augmentation.

\paragraph{Tier 2 (CLUTRR) and Tier 4 (MuSiQue) Setup.}
In CLUTRR \citep{sinha2019clutrr}, we train on $3{,}000$ stories with hop length $k \le 3$ and evaluate on $500$ stories each for $k \in [2,3]$, $k \in [4,6]$, and $k \in [7,10]$ with maximum sequence length $320$. In MuSiQue \citep{trivedi2022musique}, we construct a balanced split of $2{,}400$ training and $1{,}000$ validation instances ($50\%$ answerable, $50\%$ unanswerable via supporting bridge-passage removal across $5$ total passages), encoding question-conditioned passage nodes into a $7$-node complex with learned edge gates $w_e \in [0.05, 1.0]$.

\paragraph{Tier 3 (Inductive KG) and Matrix-Free PCG Solver.}
Across all $12$ GraIL inductive splits \citep{teru2020inductive} ($\text{WN18RR v1--v4}$, $\text{FB15k-237 v1--v4}$, and $\text{NELL-995 v1--v4}$), we extract 2-hop enclosing subgraphs around $(h, t)$ capped at $N_{\max} = 24$ nodes and $12$ neighbors per frontier expansion, removing $(h, t)$ and ranking each test triple against $50$ random negative tails using mid-rank tie breaking. In the systems scaling benchmark (Figure~\ref{fig:pcg_scaling}), the batched Jacobi-PCG solver runs up to $100$ iterations with relative residual tolerance $10^{-6}$ on small-world ring-plus-chord complexes of size $N \in \{10, 32, 64, 128, 256, 512\}$ at batch size $B=8$ and stalk dimension $d=24$.
\end{document}